\documentclass[10pt]{article}
\usepackage[preprint]{tmlr}
\usepackage[utf8]{inputenc}
\usepackage{amsmath,amssymb}
\usepackage{graphicx}
\usepackage{booktabs}
\usepackage{multirow}
\usepackage{array}
\usepackage{xcolor}
\usepackage{enumitem}
\usepackage{tikz}
\usetikzlibrary{positioning,arrows.meta}
\usepackage[colorlinks=true,linkcolor=blue!50!black,citecolor=blue!50!black,urlcolor=blue!50!black]{hyperref}
\usepackage{xurl}
\title{How Much Can Small Language Models Learn on the Job? Measuring the Learning Potential of Notes, Retrieval and LoRA for Tool Use}
\author{\name Sirisilp Kongsilp \email tai@kratai.com, sirisilp.k@ku.th \\
      \addr Decentralized Science, Inc.\\
      \addr Department of Computer Engineering, Faculty of Engineering, Kasetsart University}
\def\month{MM}
\def\year{YYYY}
\def\openreview{\url{https://openreview.net/forum?id=XXXX}}

\begin{document}
\maketitle
\begin{abstract}
Small on-device language models meet unfamiliar tools and often cannot send data away for retraining, so they would
have to learn on the job. Such learning has mostly been studied in large models, one method at a time. We build an
evaluation protocol and measure the \emph{learning potential} of six small models (0.8B--1.7B nominal parameters):
the most each gains when feedback is perfect. Each practises 1,200 multi-turn tool-use tasks built on the Berkeley
Function Calling Leaderboard's (BFCL) tools but not its questions, learning by self-written notes, retrieved examples
or fine-tuning (LoRA), while a perfect judge shows the answer or says only whether it succeeded. We test on unseen
tasks and BFCL with paired tests, and release tasks, code and results. First, learning depends on whether a model
can already solve a multi-turn task: three that could not learned almost nothing from notes or examples, but
fine-tuning taught them; of the rest, LFM2.5-1.2B learned most reliably and Qwen3.5-0.8B the most. Second, only
fine-tuning taught much, and its gains, up to 56 points on unseen practice-like tasks, shrank sharply on the
benchmark. Fine-tuning on expert answers also taught every model to call tools when none fits and cost a reasoning
model other skills. Third, models that cannot yet succeed must be shown the answer; those that can gained no less on BFCL's
multi-turn questions from their own successes, which also spared the reasoning model. Learning on the job is real but mostly
local, and should be judged per category on held-out tasks.
\end{abstract}

\section{Introduction}\label{sec:intro}
Small language models of about one billion parameters now run on phones and laptops, where they keep data private and
respond without a network \citep{wang2025comprehensive}. Increasingly they are asked to act through tools: to call
functions and APIs, often over several turns of a conversation \citep{patil2025berkeley}. Tool use is where such a model
most often meets something new, a tool or a way of combining tools that its training did not cover. Sending its data
back for retraining is often not an option, so the model would have to learn \emph{on the job}, from the tasks it does.

How much can a model of this size learn from practice, and by which route? It can learn through its context, by
writing notes about what worked \citep{suzgun2026dynamic,zhang2026agentic} or by retrieving past trajectories as worked
examples \citep{zheng2024synapse}; or through its weights, by continual fine-tuning of a small adapter
\citep{hu2022lora}. These routes are usually studied separately and with large models. Where they have been compared
\citep{mosbach2023few,ovadia2024fine,soudani2024fine}, the comparison was made once, on a fixed dataset, for classification or factual knowledge, with no feedback on the model's own attempts. Benchmarks that track learning over a
stream of tasks exist, but they mostly evaluate in-context strategies by a single score along the stream
(Section~\ref{sec:rw-eval}). Whether small models can learn tool use continually, and which route serves them, is open.

We set out to find three things: what decides whether a small model can learn tool use on the job, and so which models
are worth building on; through which route such learning happens, how far it reaches and what else it changes; and how
the kind of feedback interacts with the model's starting point. Section~\ref{sec:design} states them as research
questions.

This paper is a measurement study. Rather than propose a new learning method, we build an evaluation protocol for
learning on the job and use it to compare three existing methods under the same conditions. What we measure is each
method's \emph{learning potential}: the most a model gains from practice when the feedback is perfect. An oracle either
shows the expected calls (teaching) or says only whether the task passed (judging), so the results are a ceiling for
each method, not the behaviour of a system that must judge itself, and they show which models and routes are worth pursuing at this scale.

The protocol has four parts. A practice ground of 2,400 multi-turn tasks uses the tools, simulators and
checker of the Berkeley Function Calling Leaderboard (BFCL), but its tasks were written from the tools' documentation,
never from BFCL's questions. A fixed stream of 1,200 practice tasks, in one order per seed, is followed by every run, and a held-out probe set of
200 tasks is scored every 100 tasks with learning switched off. The final state takes the official BFCL v4 exam and is
compared with the frozen model category by category, so that side effects are visible. Every claim is tested on paired questions. We apply the protocol to six models from five
developers, of 0.8B to 1.7B nominal parameters, each learning by self-written notes, retrieved experience or continual
LoRA, with key cells repeated over three seeds (Fig.~\ref{fig:design}).

Our contributions are as follows.
\begin{itemize}[leftmargin=1.5em,itemsep=1pt,topsep=3pt]
\item We build an evaluation protocol for learning on the job, described above, that separates learning in practice,
  on unseen tasks and on the official benchmark.
\item We compare learning in context with learning in weights across six small models, under identical tasks,
  order and oracle.
\item We show that a competence floor decides the route: models that solve no multi-turn task gain at most a point or
  two from notes or worked examples, but continual LoRA lifts two of them by about ten points on the benchmark; together with how the models above
  the floor learned, this tells which models are worth building on (Section~\ref{sec:answers}).
\item We show that gains reach unseen tasks of the same kind, but on the benchmark's target category no gain above the
  floor survives correction for multiple comparisons, and only pooling its 800 multi-turn questions detects some, so a
  single benchmark category is too blunt to judge learning on the job.
\item We show that learning has side effects an overall score hides: after LoRA teaching every model calls tools when none fits,
  and expert targets harm a reasoning model's other skills while its own successes do not.
\item We show that the feedback must suit the starting point: taught examples are needed below the floor, while above
  it learning from the model's own successes gains no less on the benchmark's multi-turn questions, and significantly more for the reasoning
  model.
\item We release the code, the practice tasks and the per-question results of every run, and draw implications for
  practice (Section~\ref{sec:guidance}).
\end{itemize}
Section~\ref{sec:related} reviews related work, Section~\ref{sec:design} describes the design,
Section~\ref{sec:results} reports the results, Section~\ref{sec:discussion} discusses them, and
Section~\ref{sec:conclusion} concludes.

\section{Related work}\label{sec:related}
This study sits where three lines of work meet: language models that use tools (Section~\ref{sec:rw-tools}), small
models that run on devices and how they are trained to call tools (Section~\ref{sec:rw-train}), and models that keep
learning after deployment. Learning after deployment takes two routes: through the context, by writing notes or retrieving past
experience (Section~\ref{sec:rw-context}), or through the weights, by fine-tuning (Section~\ref{sec:rw-weights}). Benchmarks
that evaluate learning over a stream of tasks (Section~\ref{sec:rw-eval}) and studies that compare the two routes
(Section~\ref{sec:rw-position}) are discussed last, where we place our study against them.

\subsection{Tool use by language models}\label{sec:rw-tools}
Language models act through tools by interleaving reasoning with calls \citep{yao2023react}, by learning where calls
help \citep{schick2023toolformer}, or by being trained on large collections of real APIs
\citep{patil2024gorilla,qin2024toolllm}; Qu et al.~\citep{qu2025tool} survey the field. Agents built on such models now automate whole workflows \citep{liu2026automating}.
Evaluation has moved from scoring individual calls \citep{li2023apibank} to multi-turn interaction with users and stateful
environments \citep{yao2025taubench}. The Berkeley Function Calling Leaderboard (BFCL) \citep{patil2025berkeley}
combines single-turn, live, multi-turn and memory categories, and its multi-turn tasks run against executable simulators
whose final state is checked. We use its tools, simulators and checker throughout, and because public benchmarks may
leak into training data \citep{golchin2024time}, we never train or practise on BFCL's questions.

\subsection{Small models and training for tool use}\label{sec:rw-train}
Small language models are surveyed by Wang et al.~\citep{wang2025comprehensive}, who describe their memory, latency
and privacy advantages on devices and note that they struggle with complex reasoning; recent families release
instruction-tuned models of about 1B parameters
\citep{yang2025qwen3,grattafiori2024llama,meta2024llama32,gemmateam2025gemma,falconllmteam2024falcon,amini2025lfm2}, and
our six models (Section~\ref{sec:models}) come from five of these developers. Strong function-calling models, small or
large, are trained before deployment on curated or synthetic data: verified synthetic calls \citep{zhang2025xlam},
self-evolving API pools \citep{liu2025toolace}, and reinforcement learning with rule-based rewards
\citep{qian2025toolrl}. For small models specifically, TinyAgent fine-tunes 1.1B and 7B models on a curated
function-calling dataset and quantises them to run locally \citep{erdogan2024tinyagent}, and Hammer masks function names
so that small on-device models stay robust to unfamiliar tools \citep{lin2025robust}. All of these learn offline, from
data prepared for the purpose. We study the complementary setting: how much a deployed small model can \emph{learn after
deployment}, from the tasks it meets.

\subsection{Learning in context: notes, memory and retrieval}\label{sec:rw-context}
Large models adapt without weight updates by conditioning on examples \citep{brown2020language}. Several methods turn
this into learning over time: verbal self-reflection after failures \citep{shinn2023reflexion}, insights extracted from
past trajectories \citep{zhao2024expel}, reusable workflows \citep{wang2025agent}, and an evolving cheatsheet or
playbook that the model curates itself \citep{suzgun2026dynamic,zhang2026agentic}. Retrieval supplies relevant text
\citep{lewis2020retrieval} or demonstrations \citep{liu2022what}, and Synapse retrieves whole past trajectories as
exemplars \citep{zheng2024synapse}. These methods have mostly been demonstrated with large models; to our knowledge, whether a
1B-scale model can write useful lessons, or use retrieved worked examples, has not been tested systematically. Our notes method follows the
cheatsheet design, in which the model writes and curates its own notes, and our retrieval method follows Synapse,
retrieving whole past tasks with a small sentence encoder \citep{reimers2019sentence,wang2020minilm}.

\subsection{Learning in weights: continual fine-tuning and self-improvement}\label{sec:rw-weights}
Low-rank adaptation (LoRA) trains a small number of added parameters while the base weights stay fixed
\citep{hu2022lora}, which makes repeated updates cheap enough for a device. Updating a model sequentially risks
forgetting \citep{kirkpatrick2017overcoming,luo2025empirical}, commonly reduced by replaying earlier examples
\citep{rolnick2019experience}; LoRA forgets less than full fine-tuning but also learns less \citep{biderman2024lora}, and
continual instruction tuning with LoRA modules is an active area \citep{jin2025multi,shi2025continual}. Without expert
demonstrations, a model can train on its own verified successes: self-imitation \citep{oh2018self} and iterated self-training
\citep{zelikman2022star,singh2024beyond}. Many recent models reason before answering \citep{wei2022chain}, a behaviour
now trained into them directly \citep{guo2025deepseek,yang2025qwen3}, which raises the question of what fine-tuning on
answers alone does to them. STaR's rationalization, generating a rationale given the answer as a hint
\citep{zelikman2022star}, offers a way to keep the reasoning in fine-tuning targets. Our
LoRA method uses replay; its teaching arm is supervised fine-tuning on the expected calls, its judging arm is
self-imitation of the model's own passed attempts, and a third arm uses rationalization to keep a reasoning model's
reasoning in its targets.

\subsection{Evaluating learning over a stream}\label{sec:rw-eval}
Most benchmarks, BFCL included, score a model as it is. A few measure improvement along a stream of tasks. StreamBench
feeds an agent a sequence of inputs with feedback on each and tracks how its score changes \citep{wu2024streambench};
LifelongAgentBench builds interdependent tasks in three interactive environments and finds that replaying past experience in the prompt helps unevenly, and can stop helping or hurt as it grows,
because of irrelevant information and limited context
\citep{zheng2025lifelongagentbench}; Evo-Memory turns datasets into task streams to compare more than ten memory modules
\citep{wei2025evomemory}. These benchmarks mostly evaluate memory and other in-context strategies, by the score along
the stream. Our protocol differs in what it holds fixed and what it measures: it compares in-context methods with weight
updates under the same oracle, separates gains on the practice stream from gains on held-out tasks and on the official
benchmark, reports what changes in every other category, and tests each claim on paired questions.

\subsection{Comparing the two routes}\label{sec:rw-position}
Several studies compare learning in context with learning in weights. With the model and number of examples held
fixed, few-shot fine-tuning and in-context learning generalise similarly, and both vary widely and depend on model size and
the number of examples \citep{mosbach2023few}. For injecting knowledge, retrieval consistently beats fine-tuning, whether unsupervised
\citep{ovadia2024fine} or on synthetic question--answer pairs, especially for rare facts \citep{soudani2024fine}. These
comparisons are made once, on a fixed dataset, for classification or knowledge questions, and neither route receives feedback on the model's own
attempts. We compare the two routes in a
different setting: \emph{continual} learning from a stream of practice tasks, for multi-turn \emph{tool use}, in
\emph{small} models, with notes, retrieval and LoRA given identical tasks and order and the same oracle, and with the
outcome checked on the official benchmark.

\section{Study design}\label{sec:design}
\begin{figure*}[t]
\centering
\resizebox{\textwidth}{!}{%
\begin{tikzpicture}[font=\small, node distance=4mm and 7mm,
  box/.style={draw, rounded corners=2pt, align=center, minimum height=11mm, inner sep=4pt, fill=gray!6},
  eval/.style={box, fill=blue!6}, arr/.style={-{Stealth[length=2mm]}, thick}]
\node[box] (stream) {Practice stream\\1,200 tasks, one order per seed};
\node[box, right=of stream] (solve) {Solve task $t$\\(model + current state)};
\node[box, right=of solve] (oracle) {Oracle feedback\\teaching: expected calls\\judging: pass/fail};
\node[box, right=of oracle] (learn) {Learn\\notes $\cdot$ retrieval $\cdot$ LoRA};
\node[eval, below=9mm of solve] (probe) {Probe every 100 tasks\\200 unseen tasks, learning off};
\node[eval, below=9mm of learn] (exam) {Final state (task 1,200)\\BFCL v4 exam vs.\ frozen};
\draw[arr] (stream) -- (solve);
\draw[arr] (solve) -- (oracle);
\draw[arr] (oracle) -- (learn);
\draw[arr] (learn.north) -- ++(0,5mm) -| node[pos=0.25, above]{updated state, next task} (solve.north);
\draw[arr, dashed] ([xshift=-12mm]learn.south) -- ++(0,-4.5mm) -| (probe.north);
\draw[arr, dashed] (learn) -- (exam);
\end{tikzpicture}}
\caption{Study design. Each run practises on the same stream of tasks, in the same order for a given seed; only the learning method and
the feedback differ. The run's state (notes, memory or adapter) is saved every 100 tasks and scored on unseen probe
tasks; its final state takes the official benchmark.}\label{fig:design}
\end{figure*}
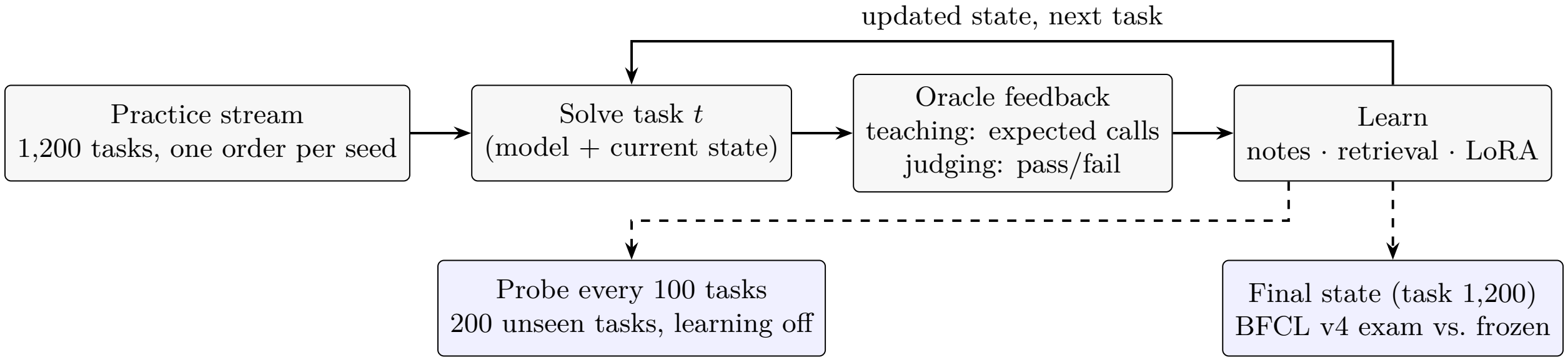

Every run follows the same loop (Fig.~\ref{fig:design}): a model works through a fixed stream of practice tasks, an
oracle gives feedback after each task, and a learning method turns the feedback into a change of state (notes, a memory
of past tasks, or an adapter) that the next task uses. Everything except the learning method and the kind of feedback is
held fixed across runs: the models and their harness, the tasks and, for a given seed, their order, the probe set and the final exam.

The design answers three questions:
\begin{itemize}[leftmargin=2.6em,itemsep=1pt,topsep=3pt]
\item[\textbf{RQ1}] What determines whether a small model can learn tool use on the job, and which of today's models
  are therefore worth building on?
\item[\textbf{RQ2}] Through which route, context or weights, does such learning happen, how far do its gains reach
  beyond the practice tasks, and what does it change in the model's other skills?
\item[\textbf{RQ3}] How does the kind of feedback, a shown answer or only a pass or fail verdict, interact with the
  model's starting point?
\end{itemize}
All three are answered in Section~\ref{sec:answers}.

We use a few terms throughout. A \emph{run} is one model learning by one method from one kind of feedback (an
\emph{arm}: teaching, judging, or teaching with the reasoning kept) with one seed; a \emph{cell} is a model, method and
arm, repeated over seeds where stated. The \emph{practice stream} is the 1,200 tasks a run learns from, the
\emph{probe set} is 200 held-out tasks scored with learning switched off, and \emph{the benchmark} is BFCL v4. A
\emph{frozen} model learns nothing: its results on practice and on the benchmark are the reference for every change,
and its probe score is a run's \emph{start}. A model is \emph{below the floor} if, frozen, it solves no multi-turn task, mostly because it makes no valid call;
the other models are above it.

\subsection{Practice ground}\label{sec:ground}
We built the practice tasks on BFCL's own multi-turn tools: eight tool classes with executable simulators (a file
system, vehicle control, stock trading, travel booking, support tickets, messaging, social posting and maths), so that
every practice task runs against the same simulators the benchmark uses. An LLM (Gemini 3 Flash) wrote 2,400 multi-turn
tasks in three generations of 800, each refining the last: the first spelled out every step in the user's requests;
the second, like BFCL's questions, left routine steps to the model (changing folder, looking up an identifier, logging
in with credentials given earlier); the third also followed BFCL's mix of tool sets. The writer saw only the tools'
documentation and simulator source code, never BFCL's questions. A task was kept only if its reference calls ran in the
simulators without error, it was checked and, where needed, corrected in a strict review by the same LLM, and the LLM, solving it through the simulators
without seeing the reference, passed it as BFCL scores it. Fig.~\ref{fig:task} shows one task. Each task gives the simulators' initial state, two to six user turns, and reference calls for each turn (one
to four). Turns per task and calls per turn are drawn, within these ranges, from the distributions counted in the answer file of
BFCL v4's multi-turn base category, and in the third generation the tool sets follow BFCL's composition: four main
sets (file system, vehicle control, trading, travel), each used alone or with one companion set.

\begin{figure}[t]
\centering\small
\fbox{\parbox{0.94\columnwidth}{\raggedright
\textbf{Tools:} vehicle control. \textbf{Initial state:} fuel level 12.5, all four doors locked, brake pedal pressed,
tyre pressures set.\\[4pt]
\textbf{User, turn 1:} ``I'm heading out on a long drive. Tell me how much fuel is in the tank and check if my tire
pressure is healthy.''\\
\textbf{Reference:} {\ttfamily displayCarStatus(option="fuel")}; {\ttfamily check\_tire\_pressure()}\\[4pt]
\textbf{User, turn 2:} ``Everything looks good. Please start the engine so I can get going.''\\
\textbf{Reference:} {\ttfamily startEngine(ignitionMode="START")}}}
\caption{A task of the practice ground (second generation; held out, so used in neither practice nor the probe). After each turn, BFCL's checker compares the simulator's state with the
state the reference calls produce, and checks that the tools' responses to the reference calls are among those to the
model's calls. The retrieval method shows a logged task to the model in this form: each user request followed by its
calls.}\label{fig:task}
\end{figure}

A task is scored with BFCL's own multi-turn checker against its hidden reference answers, so ``pass'' means here what it
means on the benchmark: after every turn the simulators' state matches the reference's and the responses contain what
the reference requires. The pool is split once and for all (seed 15): the first 1,200 tasks of the shuffled pool form the practice
stream, in that order, and the other 1,200 are held out, of which 200 (67, 67 and 66 from the three generations) form
the probe set used to measure learning on unseen tasks. Probe tasks come from the same generator as the practice tasks,
so the probe measures learning within that distribution; the BFCL exam (Section~\ref{sec:measures}) measures transfer
beyond it.

To check that probe tasks are not near-copies of practice tasks \citep{golchin2024time}, we embedded the user requests of
every task with the sentence encoder used for retrieval (Section~\ref{sec:methods}) and found, for each probe task, the
most similar practice task: the median cosine similarity is 0.68 (maximum 0.90), the same as between a practice task
and its closest other practice task (0.68, maximum 0.92), so the probe tasks are no closer to the practice stream than
its own tasks are to each other. Two of the 200 probe tasks share an
exact reference answer with a practice task, and 4.5\% share the same sequence of functions.

\subsection{Models and harness}\label{sec:models}
We study six instruction-tuned models from five developers, of 0.8B to 1.7B nominal parameters
(Table~\ref{tab:models}). We chose instruction-tuned models of about 1B parameters from current open families that BFCL and vLLM can
serve, so that together they range from models that solve no multi-turn question to one that solves a fifth of
multi-turn base, and
we include one reasoning model, Qwen3-1.7B, which writes its reasoning in a \emph{think block} before answering. Each
model runs through a BFCL \emph{handler}, the adapter that writes the tools into the prompt and parses calls from the
reply in the format the model expects: its native tool-call format for five models, and calls written as text for Gemma-3-1B. BFCL had no handler for LFM2.5 and Qwen3.5, so we wrote handlers that follow their chat templates. Models are
served by vLLM \citep{kwon2023efficient} and decode near-greedily: BFCL sets temperature 0.001, which vLLM raises to its
minimum of 0.01.

BFCL v4 sorts its questions into non-live, live, multi-turn and agentic categories, the last being memory and web search. \emph{Non-live} questions are single-turn requests
written by BFCL's authors (one, several or parallel calls); \emph{live} questions are single-turn requests contributed by
users. Both include \emph{irrelevance} questions, where no offered tool fits and the right answer is to make no call.
\emph{Multi-turn} questions are conversations against the stateful simulators, in a base form and three harder variants
(a missing function, a missing parameter, a long context); \emph{memory} questions require the model to store and later
recall information through memory tools. Our practice tasks are built for multi-turn base, the \emph{target category}.
We examine every category except web search, which needs a paid search service. Table~\ref{tab:models} gives each
model's frozen scores; for Falcon3-1B, whose leaderboard entry is public, our harness reproduces it (11.1 overall), and an earlier check
reproduced the published scores of Qwen3-1.7B.
Three models, Llama-3.2-1B, Falcon3-1B and Gemma-3-1B, solve no multi-turn question when frozen: they are below the
floor, and they let us test whether a method can lift a model that starts at zero.

\begin{table*}[t]
\centering
\caption{Models and their frozen BFCL v4 scores (\%). Overall: BFCL's weighted score, with web search, which we did not run, counted as zero. Non-live and live: accuracy on
the questions that need a call (irrelevance is scored separately). Multi-turn: mean of its four categories. Parameters: total in the released weights, embeddings included. Handler: BFCL's own (FC: native
function calling; prompt: calls written in text) or ours. Sources:
\citep{yang2025qwen3,amini2025lfm2,liquidai2026introducing,qwenteam2026qwen35,meta2024llama32,falconllmteam2024falcon,gemmateam2025gemma}.}\label{tab:models}
\footnotesize\setlength{\tabcolsep}{4.5pt}
\begin{tabular}{@{}lllrrrrrrr@{}}
\toprule
Model & Developer & Handler & Params & Overall & Non-live & Live & Multi-turn & Multi-turn base & Memory \\
\midrule
Qwen3-1.7B$^{\ast}$ & Alibaba   & BFCL, FC     & 2.03B & 30.0 & 83.9 & 73.9 & 15.9 & 20.0 & 8.4 \\
LFM2.5-1.2B         & Liquid AI & ours         & 1.17B & 23.9 & 67.4 & 63.8 &  4.5 &  9.0 & 7.1 \\
Qwen3.5-0.8B        & Alibaba   & ours         & 0.87B & 20.7 & 47.3 & 56.8 &  5.4 &  8.5 & 4.5 \\
Llama-3.2-1B        & Meta      & BFCL, FC     & 1.24B & 10.7 & 37.9 & 11.8 &  0.0 &  0.0 & 2.6 \\
Falcon3-1B          & TII       & BFCL, FC     & 1.67B & 11.1 & 10.0 &  3.0 &  0.0 &  0.0 & 5.4 \\
Gemma-3-1B          & Google    & BFCL, prompt & 1.00B &  7.1 & 20.0 & 11.8 &  0.0 &  0.0 & 3.2 \\
\bottomrule
\end{tabular}
\par\smallskip{\footnotesize $^{\ast}$Reasoning model (writes a think block before answering).}
\end{table*}

\subsection{The learning loop and feedback}\label{sec:loop}
A run solves the 1,200 practice tasks one at a time in the fixed order. After each task the oracle gives feedback and the
learning method takes it in: notes and retrieval update the run's state at once, LoRA every 10 tasks
(Section~\ref{sec:methods}); the next task uses the updated state. The oracle holds each task's reference calls and runs
BFCL's checker, and its feedback is one of two kinds. Under \emph{oracle teaching} the method receives the expected calls
of every task; the notes method, which learns by reflecting on its attempt, also receives whether the task passed and
the checker's message. Under \emph{oracle judging} the method receives only whether the task passed. In deployment,
teaching stands for a user or supervisor who shows what should have been done, and judging for a signal of success
alone, such as a user's confirmation or a check that the intended effect happened. A \emph{frozen} run learns nothing;
it solves all 2,400 tasks once and is the reference against which every learning run is compared, task by task.

The oracle makes the feedback perfect: the study measures the most each method can learn from a correct signal, its
learning potential, rather than a deployable system that must judge itself (Section~\ref{sec:limits}). Each method takes
the feedback in its own form: the notes method reads it with a transcript of its attempt and writes a lesson, the
retrieval method stores the calls, and LoRA trains on them.

\subsection{Learning methods}\label{sec:methods}
All three methods are meant to run on the device itself: none needs a larger model or an external service, and none
changes the base weights. Notes and retrieval need no training: notes use the model's own inference to write and curate lessons, and
retrieval adds a small sentence encoder; LoRA also needs training, whose cost we report in Section~\ref{sec:res-cost}. In
knowledge-systems terms, the three keep what is learned in three forms: as explicit rules the model writes for itself
(notes), as stored cases retrieved by similarity, as in case-based reasoning \citep{aamodt1994case} (retrieval), and as
parameters (LoRA). Their settings are listed in Table~\ref{tab:settings}; the exact prompts are in the released
code (Section~\ref{sec:compute}). The settings were fixed before the full runs, from common practice and from the
practical limits found in pilots (memory, time per task); none was tuned on the probe set or on the benchmark.

\begin{table*}[t]
\centering
\caption{Settings of the three learning methods and of the reasoning-kept arm.}\label{tab:settings}
\small
\begin{tabular}{@{}ll>{\raggedright\arraybackslash}p{0.7\textwidth}@{}}
\toprule
Method & Setting & Value \\
\midrule
\multirow{4}{*}{Notes}
 & Lesson & one per task, written by the model from its attempt and the feedback (under 30 words) \\
 & Repeats & a lesson overlapping a kept note by word Jaccard $\ge 0.6$ is dropped \\
 & Size limit & 600 tokens; above it the model merges and trims its notes \\
 & Placement & one system message at the start of every task \\
\midrule
\multirow{5}{*}{Retrieval}
 & Memory & every task (teaching) or every passed task (judging), logged verbatim \\
 & Encoder & all-MiniLM-L6-v2 \citep{wang2020minilm,reimers2019sentence}, 22M parameters, on the CPU \\
 & Candidates & logged tasks using the same tool classes, ranked by cosine similarity of the user requests \\
 & Examples & up to 3 within 1,200 tokens (600 in a budget check for Qwen3-1.7B) \\
 & Placement & one system message at the start of every task \\
\midrule
\multirow{6}{*}{LoRA}
 & Adapter & rank 16, $\alpha$ 32, no dropout, on the attention and MLP projections (see text) \\
 & Optimiser & AdamW, learning rate $10^{-4}$, batch 1, 4-step gradient accumulation, clipping 1.0 \\
 & Update & every 10 tasks: one pass over new examples plus replayed ones \citep{rolnick2019experience}, $2\times$ as many \\
 & Loss & answer tokens only; examples over 12,288 tokens or out of GPU memory skipped \\
 & Serving & new adapter hot-loaded into vLLM after each update (120 updates in a teaching run) \\
 & Targets & teaching: expected calls in the model's format; judging: the model's own passed attempts \\
\midrule
\multirow{4}{*}{\shortstack[l]{LoRA,\\reasoning\\kept}}
 & Training & as LoRA teaching (Qwen3-1.7B only) \\
 & Reasoning & written by the base model at each step, given the expected reply as a hint \\
 & Length & at most 512 tokens, cut at the last full sentence \\
 & Filter & sentences that mention the hint dropped; trained on with the calls \\
\bottomrule
\end{tabular}
\end{table*}

\subsubsection{Self-written notes}
The notes start empty. After each task, the same model reads a transcript of its attempt (the user turns, its calls and
the tools' replies) and the feedback, and writes one lesson of under 30 words, sampled at temperature 0.7. A lesson that
mostly repeats a note already kept is dropped. The notes go into a system message at the start of every task; above
the size limit, the model rewrites them as at most 12 bullet points, and if they are still too long, the oldest notes
are dropped. This follows the design of an evolving
cheatsheet that the model curates itself \citep{suzgun2026dynamic}.

\subsubsection{Retrieved experience}
The memory starts empty. Every finished task is logged verbatim, with its tool classes, the user's request in each turn,
and the calls: the expected calls of every task under teaching, and the model's own calls of passed tasks only under
judging. Before each task, the logged tasks that use the same tool classes are ranked by the cosine similarity of their
user requests to the new task's, embedded with a small sentence encoder \citep{wang2020minilm,reimers2019sentence};
the top tasks within the budget go into a system message as worked examples, with calls written in BFCL's reference
syntax. Whole tasks are used, not summaries, as in trajectory-as-exemplar prompting \citep{zheng2024synapse}.

\subsubsection{Continual LoRA}
A LoRA adapter \citep{hu2022lora} is trained every 10 tasks on the examples gathered since the last update, together
with replayed earlier examples \citep{rolnick2019experience}, and then loaded into the running vLLM server, so that the
next task uses it. The adapter targets the attention and MLP projections by their standard names; in LFM2.5 only the
query, key and value projections carry these names, and Qwen3.5's linear-attention layers have none, so those parts
are not adapted.

Under teaching, the training examples are the expected calls written in the model's own tool-call format. To obtain
exactly the prompts the model would see, including the tools' outputs, the expected calls of each turn are replayed
through the model's own handler with a stand-in for the model that returns them as its answers; the resulting prompt--answer pairs are
the examples. Each turn ends with a scripted closing reply, also trained on, so that the model learns to end a turn: in
a pilot without it, the model kept calling tools until the turn was cut off. Before any run we checked 30 tasks per
model: every replay passed the checker, and for the four models with BFCL's own handlers every rendered answer decoded
back to the expected calls (our two handlers parse calls only while querying, so this check does not apply to them). For Qwen3-1.7B the
targets open with an empty think block, which is kept out of the loss.

Under judging, the examples are the model's own prompts and answers from tasks that passed, its reasoning included: a
form of self-imitation \citep{oh2018self,zelikman2022star}. A model that passes no task learns nothing.

\subsubsection{Teaching with the reasoning kept}
Training a reasoning model on targets with an empty think block may teach it to stop reasoning, besides teaching it the
calls. Plain teaching did harm Qwen3-1.7B in the first runs (Section~\ref{sec:res-reasoning}), so to separate the two we added
a third LoRA arm for Qwen3-1.7B that keeps reasoning in the targets. At each step of the replay,
the base model (not the adapter) sees the conversation so far and a one-off hint showing the correct next reply, and is
asked to reason briefly about why that reply is right without mentioning the hint, as in STaR's rationalization
\citep{zelikman2022star}. The reasoning is capped at 512 tokens, cut at the last full sentence, and stripped of any
sentence that mentions the hint; it opens the target and is trained on with the calls. Because it is written during the
replay, later steps of a turn see the reasoning of earlier steps, as they would when the model answers for itself.

\subsection{Runs}\label{sec:runs}
Table~\ref{tab:runs} lists the runs. Seed 15 practises in the split's order; seeds 16 and 17 practise on the same 1,200
tasks in other orders, with the probe set and exam unchanged. The seed also sets the random choices made while learning:
which earlier examples LoRA replays, and the sampling of lessons in the notes method. Three seeds were run where the main claims rest: LoRA teaching
for every model except Falcon3-1B, whose single run supports the same claim as Llama's and Gemma's; both LoRA arms of
Qwen3-1.7B; and the reasoning-kept arm. Every other cell has one seed (15). LoRA and retrieval runs that learn nothing
(judging for models that pass no practice task) end as the frozen model and are not examined again.

\begin{table}[t]
\centering
\caption{Runs. Every learning run practises on the same 1,200 tasks; the frozen runs solve all 2,400. T: oracle
teaching; J: oracle judging. Three seeds for the six LoRA cells the main claims rest on and for the reasoning-kept
arm; retrieval adds a 600-token-budget run for Qwen3-1.7B.}\label{tab:runs}
\small
\begin{tabular}{@{}llrl@{}}
\toprule
Method & Arms & Runs & Seeds \\
\midrule
Frozen                 & --           & 6  & 15 \\
Notes                  & T, J         & 12 & 15 \\
Retrieval              & T, J         & 13 & 15 \\
LoRA                   & T, J         & 24 & 15--17 \\
LoRA, reasoning kept   & T (Qwen3)    & 3  & 15--17 \\
\bottomrule
\end{tabular}
\end{table}

\subsection{Measures}\label{sec:measures}
We measure learning in three ways. \emph{Gain over frozen} compares each practice task's result with the frozen run's on
the same task, so that differences in task difficulty cancel; we report it over all 1,200 tasks. Because it averages
over the whole stream, including the early tasks before anything was learned, it understates what the final state can do;
the probe measures that.
The \emph{probe curve} scores the run's state saved every 100 tasks (its notes, memory or adapter) on the 200 probe tasks
with learning turned off, giving 13 points per run including the base model. The \emph{BFCL exam} scores the final state
(task 1,200) on the BFCL v4 exam with the same harness as the frozen models: notes go into the prompt of every question,
as they were in every practice task;
retrieved examples go into multi-turn questions, the only ones with logged tasks that use the same tools; adapters are
merged into the weights. We report the change against the frozen score in every category, with multi-turn base as the
target. Outside multi-turn we separate questions that need a call from
questions where no tool fits and the right answer is to make none (BFCL's irrelevance questions), because the two can
move in opposite directions. Together, these gains under oracle feedback are our measure of a method's learning
potential for a model.

\subsection{Statistical analysis}\label{sec:stats}
Every comparison is paired: the same tasks or questions, solved or not, under two conditions. A single run is compared
with its reference (the frozen model on practice, the start on the probe, the frozen score on BFCL), LoRA with retrieval and retrieval with notes for the same model and arm, and LoRA's arms with each other for the same
model and seeds, with McNemar's exact test on the discordant pairs
\citep{mcnemar1947note,dietterich1998approximate} and a 95\% paired bootstrap interval over tasks or questions
\citep{efron1993introduction}. For cells and comparisons over three seeds we report the mean over seeds, test it with a paired sign-flip
test of the per-question seed mean, and give a bootstrap interval over questions. Tests are corrected with Holm's method
\citep{holm1979simple} within each family: all runs against their frozen score on BFCL multi-turn base, the same in BFCL's other
groups, all runs on the probe, all runs on practice, the method comparisons, the comparisons of LoRA arms, the three-seed cells, and the calling and abstaining grid behind
Fig.~\ref{fig:overcalling}.

\subsection{Implementation and compute}\label{sec:compute}
We used bfcl-eval 2026.3.23, vLLM 0.8.5 for four models (the version bfcl-eval pins) and vLLM 0.33 or
0.34 for LFM2.5 and Qwen3.5 (the latest release when each machine was set up), and PEFT \citep{mangrulkar2022peft} for LoRA. Each run used one NVIDIA L4 (24\,GB) or A100
(40\,GB) GPU on Google Cloud, which runs of the same model sometimes shared; under LoRA, the vLLM server used about half of the GPU's memory and the trainer
the rest. A learning run took between 1.4 and 34 hours of task time. The code, including every prompt, the practice tasks, the split and the per-question results of every run
are openly available, and the full run logs and adapters are available on request (see Data availability).

\section{Results}\label{sec:results}
We report each method in turn (Sections~\ref{sec:res-notes}--\ref{sec:res-reasoning}), in the order of
Section~\ref{sec:methods}, then compare them (Section~\ref{sec:bfcl}) and give their cost (Section~\ref{sec:res-cost}).
For each method we give the gain over the frozen model on practice, the change on the probe, the change on BFCL
multi-turn base against the frozen score, and any significant change in BFCL's other groups. Three-seed cells are reported as
the mean with a 95\% interval over questions, single runs as the change with McNemar's $p$; ``significant'' means a Holm-adjusted $p<0.05$ within its family of tests (Section~\ref{sec:stats}).
Section~\ref{sec:answers} draws these results together as answers to the research questions.

Frozen, the six models span the range the study needs. On the practice tasks Qwen3-1.7B solves 52.8\%, LFM2.5 30.0\%
and Qwen3.5 25.9\%; on the probe they start at 51.0\%, 26.0\% and 25.5\%. Llama, Falcon and Gemma solve none, and
they fail in a different way. A multi-turn task fails at its first wrong turn, and for Llama and Gemma that is a turn in
which they make no valid call, in 99.3\% and 99.8\% of the pool's 2,400 tasks. Instead of calling a tool they answer
in prose or write code: asked on BFCL to find files, Llama named the function to use and then wrote its own Python
function instead of calling it. Falcon either makes no valid call (37\%) or fails with errors from overrunning its short
context window (60\%). The models above the floor fail mostly by calling wrongly: LFM2.5 and Qwen3-1.7B leave the wrong
state or responses in 62\% and 39\% of the tasks, and Qwen3.5 keeps calling until the turn is cut off in 31\%.

\subsection{Self-written notes}\label{sec:res-notes}
\begin{figure*}[t]
\centering
\includegraphics[width=\textwidth]{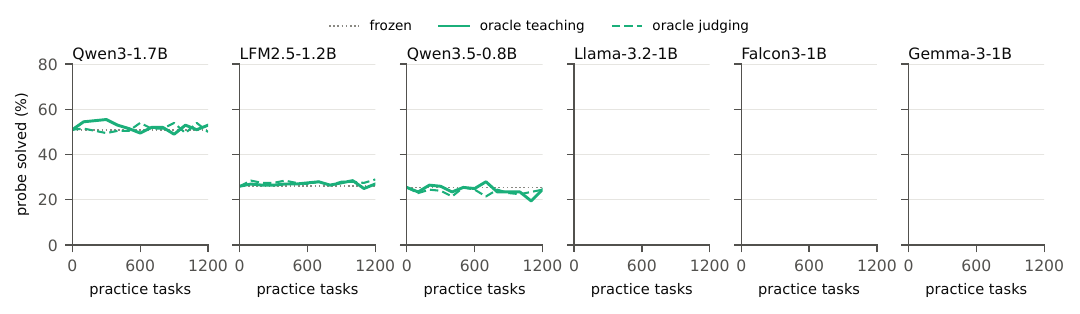}
\caption{Self-written notes: probe score every 100 practice tasks. Solid: oracle teaching; dashed: oracle judging;
dotted: the frozen model. Figs.~\ref{fig:retrieval} and~\ref{fig:lora} use the same layout and scale.}\label{fig:notes}
\end{figure*}
Notes produced no measurable learning (Fig.~\ref{fig:notes}). Against the frozen model on the same practice tasks, no
run changed by more than 3.4 points and none significantly; on the probe every run ended within 3 points of its start,
and on BFCL multi-turn base within 2 points of its frozen score.

The lessons show why. In every run, 70 to 100\% of them named no function of the tools at all; they were maxims such as
``Always validate tool parameters before execution to ensure accuracy'' (LFM2.5) or ``Carefully analyze instructions before executing any tool to ensure accurate task completion'' (Gemma). By the overlap test the method uses to drop repeats (word Jaccard of 0.6 or more), 27 to 96\% of lessons
nearly repeated one of the previous 50, so the notes, held under 600 tokens, cycled through a few such rules. Where a lesson was specific, it could
be wrong: 18 of the 27 lines in Qwen3.5's final notes under teaching told it, in different words, to ``verify
credentials via \texttt{pwd()} before every API call to prevent silent failures'', although \texttt{pwd} only prints the current folder. The three
models below the floor passed no practice task with or without notes, so their lessons never drew on a success.

Notes did shift the balance between calling and abstaining, because they enter every BFCL prompt, single-turn questions
included: LFM2.5 and Qwen3.5 called more and abstained less (Qwen3.5 under teaching abstained correctly 71 points less
often), while Llama and Gemma called less and abstained more.

\subsection{Retrieved experience}\label{sec:res-retrieval}
\begin{figure*}[t]
\centering
\includegraphics[width=\textwidth]{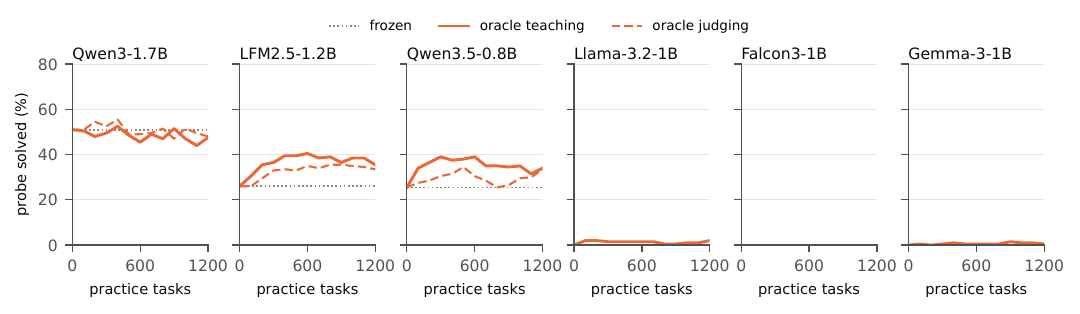}
\caption{Retrieved experience: probe score every 100 practice tasks, in the layout of Fig.~\ref{fig:notes}.}
\label{fig:retrieval}
\end{figure*}
Retrieval helped while practising: the gain over frozen was significant for LFM2.5 under teaching (+9.1 points) and for
Qwen3.5 under teaching and judging (+13.9, +8.6), small but significant for Llama and Gemma (+1.0, +1.2), and
negative for Qwen3-1.7B under teaching ($-$6.0). On the probe the changes were of similar size for LFM2.5 (+9.5) and
smaller for Qwen3.5 (+8.5), but with 200 tasks instead of 1,200 neither was significant after correction
(Fig.~\ref{fig:retrieval}). On BFCL multi-turn base, LFM2.5 and Qwen3.5 gained 3.5 to 5.5 points, none significant
(best: LFM2.5 teaching, +5.5, $p=0.019$ before correction). Pooled over BFCL's four multi-turn categories (800 questions),
LFM2.5's gain under teaching, +3.4, was significant.

The examples are written in BFCL's reference syntax rather than in each model's own call format, so a model must
carry them over into its own. For Qwen3-1.7B, whose prompts also carry its reasoning, they lowered practice by 6 points. Halving the budget to 600 tokens, to test whether prompt length was the limit, reduced
that loss to 2.7 points and changed nothing significantly on the probe or on multi-turn base. Outside multi-turn,
retrieval changed nothing it could change: single-turn and memory questions use other tools and receive no examples,
so the model there is the frozen one, and its scores moved only by run-to-run variation (Section~\ref{sec:limits}).

\subsection{Continual LoRA}\label{sec:res-lora}
\begin{figure*}[t]
\centering
\includegraphics[width=\textwidth]{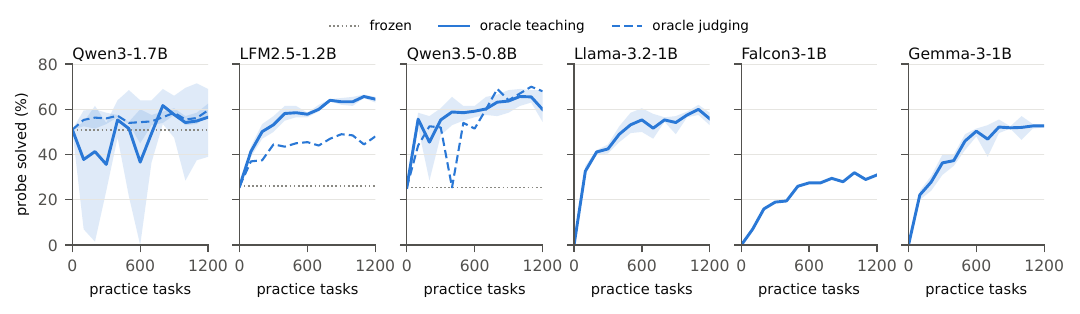}
\caption{Continual LoRA: probe score every 100 practice tasks, in the layout of Fig.~\ref{fig:notes}. Cells with three
seeds show the seed mean with the range shaded (teaching: all but Falcon; judging: Qwen3-1.7B). Under judging the
models below the floor pass no task and learn nothing.}\label{fig:lora}
\end{figure*}
Under teaching, LoRA produced the largest gains on our tasks (Fig.~\ref{fig:lora}). Over three seeds, the gain over frozen across the 1,200 practice tasks was
+49.4 points for Llama, +41.6 for Gemma, +36.2 for Qwen3.5 and +29.1 for LFM2.5, and the probe rose by +55.8, +52.7,
+34.5 and +38.5; Falcon, with one seed, rose by +31 on the probe. All of these are significant. On BFCL multi-turn base
the picture changes: Llama (+10.3, interval 6.8 to 14.0) and Gemma (+11.0, 7.3 to 15.0) gained significantly in every
seed, but LFM2.5 (+3.5), Qwen3.5 (+5.7, $p=0.024$ before correction) and Falcon (+3, one seed) did not; pooled over BFCL's four multi-turn categories, one Qwen3.5 seed did
gain significantly (+7.6). LoRA's training skipped examples that were too long or did not fit in the GPU's
memory 729 times in Falcon's run and 315 to 441 times in each of Gemma's three runs; no other teaching run skipped
any. Qwen3.5's three seeds also differed on the probe (54.5 to 68.5 at task 1,200; one seed fell to 28.5 at task 200 and
recovered), whereas LFM2.5's ended within 2.5 points of each other.

Under judging, LoRA learned where the model already passed tasks: the probe rose significantly for LFM2.5 (+22) and
Qwen3.5 (+42.5), while their gains on BFCL multi-turn base (+4.5 and +9) were not significant after correction;
pooled over the four multi-turn categories, Qwen3.5's (+6.0) was. The models below the floor,
passing no task, learned nothing.

\begin{figure*}[t]
\centering
\includegraphics[width=\textwidth]{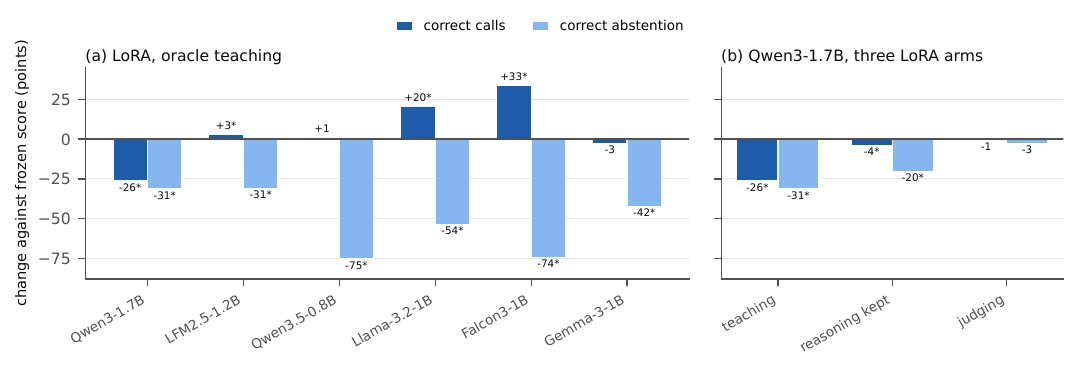}
\caption{Over-calling after LoRA: change against the frozen score in BFCL's single-turn and live questions that need a call
(correct calls) and in those where no tool fits and the right answer is no call (correct abstention). (a) Oracle teaching,
all six models; (b) Qwen3-1.7B under the three LoRA arms. Seed 15 for every bar. *: significant (McNemar's test,
Holm-corrected). Every run, measure and test is in the released data.}
\label{fig:overcalling}
\end{figure*}
LoRA changed behaviour outside multi-turn in one consistent way (Fig.~\ref{fig:overcalling}a): every model learned to
call a tool even when none fitted. Correct abstention fell by 31 to 75 points for all six models under teaching, and by
30 for LFM2.5 and 63 for Qwen3.5 under judging, all significant. Asked ``How many calories does an apple have?'' with
only a tool for estimating litigation costs on offer, frozen Llama replied that it had no function for this; after LoRA
teaching it called {\ttfamily calculate\_litigation\_cost(length\_in\_days=5, complexity='low')}. At the same time
correct calls rose for Llama (+20), Falcon (+33) and, slightly, LFM2.5 (+3). Separately, memory scores fell significantly under teaching for four
models, by 4.5 to 8 points, to zero for Qwen3.5 in every seed.

\subsection{Teaching with the reasoning kept}\label{sec:res-reasoning}
\begin{figure}[t]
\centering
\includegraphics[width=0.62\textwidth]{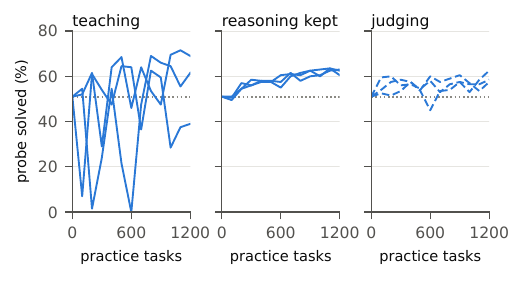}
\caption{Qwen3-1.7B under the three LoRA arms: probe score every 100 practice tasks, one line per seed, on the scale
of Figs.~\ref{fig:notes}--\ref{fig:lora}; dotted: the frozen model.}
\label{fig:reasoning}
\end{figure}

For Qwen3-1.7B we compare keeping the reasoning with the two other LoRA arms, plain teaching and judging
(Table~\ref{tab:arms}, Fig.~\ref{fig:reasoning}). The three arms diverged.

Plain teaching on expert calls made learning erratic. The probe ended between $-$12 and +18 points from its start,
depending on the seed, practice fell by 5.8 points against the frozen model, and BFCL's live and non-live scores fell in
every seed: the model lost correct calls ($-$26) as well as correct abstention ($-$31) in seed 15
(Fig.~\ref{fig:overcalling}b). Keeping the reasoning in the targets made learning steady, with the three seeds ending within about 3 points of each
other, and cut the losses in live and non-live by more than half (both significant against plain teaching). But this arm was the only one to
lower multi-turn base significantly, by 8.2 points (7 to 9 in every seed). Judging, on the model's own passed attempts
with its own reasoning, raised the probe by 8.5 points, lowered no BFCL group significantly in any seed, and gained 7.3 points more than
plain teaching on multi-turn base (significant).

\begin{table}[t]
\centering
\caption{Qwen3-1.7B under the three LoRA arms: change in points, mean over three seeds (calls and abstention: seed 15).
Practice against the frozen model, probe against the start, BFCL against the frozen score. *: significant (three-seed
cells: sign-flip test; BFCL groups: in every seed; calls and abstention: McNemar's test). Seed standard deviation of the
probe change: 15.6, 1.3 and 2.6. Memory changes of a few points are within run-to-run variation
(Section~\ref{sec:limits}).}\label{tab:arms}
\small
\begin{tabular}{@{}lrrr@{}}
\toprule
Measure & Teaching & Reasoning kept & Judging \\
\midrule
Practice                & $-$5.8*  & +7.4*    & +2.8   \\
Probe                   & +5.5     & +11.0*   & +8.5*  \\
Multi-turn base         & $-$4.3   & $-$8.2*  & +3.0   \\
Live & $-$26.0* & $-$12.0* & $-$1.3 \\
Non-live                & $-$20.3* & $-$5.5*  & $-$0.5 \\
Memory & $-$7.3* & +1.4 & +4.9 \\
Correct calls           & $-$26*   & $-$4*    & $-$1   \\
Correct abstention      & $-$31*   & $-$20*   & $-$3   \\
\bottomrule
\end{tabular}
\end{table}

\subsection{The methods compared}\label{sec:bfcl}
Table~\ref{tab:bfcl} puts the methods side by side on BFCL multi-turn base. On the probe, LoRA beat retrieval
significantly for LFM2.5 and Qwen3.5 under both arms and for the three models below the floor, by 14.5 to 56.5 points; for
Qwen3-1.7B the two did not differ significantly, and retrieval and notes could not be told apart after correction. On BFCL multi-turn base, LoRA
beat retrieval only for Llama (+8) and Gemma (+11); for LFM2.5 and Qwen3.5 the two were indistinguishable ($-$3.5 to
+4, all $p>0.16$), and for Qwen3-1.7B under teaching LoRA was significantly worse ($-$10). Outside multi-turn, LoRA moved
every model from abstaining towards calling (Fig.~\ref{fig:overcalling}), retrieval left the balance unchanged, and notes moved it in either direction (Section~\ref{sec:res-notes}). Between LoRA's arms, judging gained 2.5 and 2.0
points more than teaching on multi-turn base for LFM2.5 and Qwen3.5 in the same seed (not significant) and 7.3 more for
Qwen3-1.7B over three seeds (significant); teaching gained 17 points more on LFM2.5's probe, and Qwen3.5 lost 11 points
more on non-live questions under judging (both significant).

\begin{table*}[t]
\centering
\caption{BFCL v4 multi-turn base: change against the frozen score (points). T: oracle teaching; J: oracle judging. Three-seed
cells: mean [95\% interval over questions]; other cells: seed 15. *: significant after Holm correction. --: not examined
(nothing learned, so the final state is the frozen model). Retrieval with a 600-token budget for Qwen3-1.7B: $-$3.0.}
\label{tab:bfcl}
\footnotesize\setlength{\tabcolsep}{4pt}
\begin{tabular}{@{}lrrrrrrrr@{}}
\toprule
& & \multicolumn{2}{c}{Notes} & \multicolumn{2}{c}{Retrieval} & \multicolumn{2}{c}{LoRA} & \\
\cmidrule(lr){3-4}\cmidrule(lr){5-6}\cmidrule(lr){7-8}
Model & Frozen (\%) & T & J & T & J & T & J & Reasoning kept \\
\midrule
Qwen3-1.7B   & 20.0 & $-$2.0 & +1.0 & +1.0 & +3.0 & $-$4.3 [$-$9.7, 0.8] & +3.0 [$-$1.7, 7.7] & $-$8.2* [$-$13.0, $-$3.5] \\
LFM2.5-1.2B  &  9.0 & +1.0 & +1.5 & +5.5 & +3.5 & +3.5 [$-$0.8, 8.2] & +4.5 & \\
Qwen3.5-0.8B &  8.5 & +1.0 &  0.0 & +4.0 & +5.0 & +5.7 [1.0, 10.5] & +9.0 & \\
Llama-3.2-1B &  0.0 &  0.0 &  0.0 &  0.0 & -- & +10.3* [6.8, 14.0] & -- & \\
Falcon3-1B   &  0.0 &  0.0 &  0.0 &  0.0 & -- & +3.0 & -- & \\
Gemma-3-1B   &  0.0 &  0.0 &  0.0 & +0.5 & -- & +11.0* [7.3, 15.0] & -- & \\
\bottomrule
\end{tabular}
\end{table*}

\subsection{Cost}\label{sec:res-cost}
Measured on server GPUs, the methods differ in where their cost falls. Notes and retrieval need no training but lengthen
every prompt: notes by 160 to 540 tokens (0.9--3.3\,KB, capped) and retrieval by up to 1,200 tokens; retrieval's memory
also grows with every task, to 1.26\,MB after 1,200, and notes need one extra generation per task to write the lesson. A
practice task took 4 to 11\,s with either method on a shared L4, except for the reasoning model (76 to 79\,s with
notes on an L4, 24\,s with retrieval on an A100, each shared by three runs). LoRA adds nothing to the prompt once its 3.5--70\,MB adapter is merged, but training
dominates its time: under plain teaching, training took 70 to 98\% of each practice task's time, and one update, every
10 tasks, took 1 to 16 minutes on a dedicated A100 (LFM2.5 fastest, Qwen3.5 slowest). On a phone or laptop these updates
would take longer and would have to run while the device is idle. The cost of every run is in the released data
(Section~\ref{sec:compute}).

\section{Discussion}\label{sec:discussion}
We first answer the three research questions (Section~\ref{sec:answers}) and then discuss what the answers raise: why only
weights lift models from zero (Section~\ref{sec:floor}), the side effects of learning (Section~\ref{sec:side}), what
fine-tuning does to a reasoning model (Section~\ref{sec:reasoningft}) and what one benchmark category can detect
(Section~\ref{sec:transfer}). We end with the limits of the study (Section~\ref{sec:limits}) and, given them, the
implications for practice (Section~\ref{sec:guidance}).

\subsection{Answers to the research questions}\label{sec:answers}
\textbf{RQ1: what determines learning, and which models to build on.} The deciding factor is a floor. The three
models that solve no multi-turn task when frozen, Llama-3.2-1B, Falcon3-1B and Gemma-3-1B, learned almost nothing from
notes or worked examples, but continual LoRA on taught examples lifted all three on our tasks, and Llama and Gemma by 10
to 11 points on BFCL multi-turn base. Above the floor, LFM2.5-1.2B learned the most steadily and cheaply (its seeds ended
within 2.5 points of each other on the probe, and an update took about a minute), and Qwen3.5-0.8B learned the most
(probe +42.5 under judging), though less steadily and more slowly (Sections~\ref{sec:res-lora} and~\ref{sec:res-cost}).
Qwen3-1.7B, the strongest frozen model, learned safely only from its own successes, and Falcon3-1B, whose prompts
overran its context, was the weakest candidate. These verdicts hold for oracle feedback and this domain.

\textbf{RQ2: which route, how far, and what else changes.} At this scale, learning happened mainly through the weights;
its gains reached unseen tasks of the same kind but the official benchmark only in part; and it changed the model's
habits outside the practised skill. Self-written notes changed nothing measurable on practice, on the probe or on the
benchmark's multi-turn questions. Retrieved worked examples helped while practising but not significantly beyond it,
except once on BFCL, pooled over its multi-turn categories. Continual LoRA gave by far the largest gains on our tasks
and the only gains on the benchmark's target category, for Llama and Gemma; above the floor, its benchmark gains were a
few points (Section~\ref{sec:transfer}). It also taught every model to call tools when none fits
(Section~\ref{sec:side}) and, under plain teaching, harmed the reasoning model's other skills
(Section~\ref{sec:reasoningft}).

\textbf{RQ3: feedback and starting point.} The two kinds of feedback suit different starting points. Below the floor
only teaching works: judging learns from passed tasks, and a model that passes none learns nothing. Above it, LoRA
judging gained no less than teaching on the benchmark's multi-turn questions, and for the reasoning model significantly
more (+7.3 points on multi-turn base over three seeds), although teaching gained more on our own tasks for LFM2.5, and
Qwen3.5 lost 11 points more on non-live questions under judging (Section~\ref{sec:bfcl}). For the reasoning
model, judging was also the only LoRA arm without harm (Section~\ref{sec:reasoningft}). It is not a cure for
over-calling, however: LFM2.5 and Qwen3.5 lost correct abstention under judging too (Section~\ref{sec:res-lora}).
These results suggest a schedule we did not test: teach a model until it can succeed, then let it learn from its own
verified successes.

\subsection{Why only weights lift models from zero}\label{sec:floor}
Below the floor, only weight updates lifted a model by more than a point or two. We read this as a
minimum competence that in-context learning needs and that weights can supply: Llama and Gemma failed almost every task
by producing no valid call, answering in prose or writing code instead, so an example of the right call had nothing to
build on, whereas LFM2.5, which already produced calls, did gain from retrieval while practising.

Two other explanations fit less well. Retrieved examples are written in BFCL's reference syntax rather than in each
model's own call format, so a weak model might simply fail to carry them over; but the notes, which are plain advice,
failed as completely, and LoRA, which trains on the model's own format, succeeded. Falcon's prompts overran its short
context in 60\% of its frozen tasks, which may explain why its BFCL gain was smaller than Llama's and Gemma's (its
training also skipped about twice as many examples as Gemma's, but Gemma still gained clearly); but Llama and Gemma failed by not
calling, not by running out of room. In-context learning is known to grow with model size \citep{brown2020language},
and the floor may be where that ability runs out for a given task.

The floor also reverses what earlier comparisons found for other kinds of learning, where the context route did as well as
fine-tuning or better: few-shot fine-tuning and in-context learning generalised similarly \citep{mosbach2023few}, and
retrieval beat fine-tuning for injecting knowledge \citep{ovadia2024fine,soudani2024fine}. For a procedural skill in a
small model, weights were the only route that worked below the floor. Self-written notes, which improved large models in
the cheatsheet and playbook designs \citep{suzgun2026dynamic,zhang2026agentic}, did not help any model at this scale; the
generic, repeated lessons of Section~\ref{sec:res-notes} are an extreme form of the brevity bias and context collapse
that Zhang et al.~\citep{zhang2026agentic} describe in evolving contexts. LifelongAgentBench found that replaying past
experience in the prompt helps unevenly across models and tasks, that more of it can stop helping or even hurt because
of irrelevant information and limited context, and that reasoning models, with their long reasoning, do worse with it
\citep{zheng2025lifelongagentbench}. We see the same limits in small models: retrieved examples gave significant gains
on practice, but on BFCL only in one run pooled over its multi-turn categories, and they lowered practice for our
reasoning model. Which route is open to a small model is
therefore decided before any choice of method, and a frozen check on a few tasks tells which.

\subsection{Side effects of learning}\label{sec:side}
Learning changed more than the skill being practised. The largest change was not a lost skill but a changed habit
(Fig.~\ref{fig:overcalling}): after LoRA teaching, every model called a tool when none fitted, losing 31 to 75 points
of correct abstention, and LFM2.5 and Qwen3.5 did so under judging too, while Llama, Falcon and, slightly, LFM2.5 called correctly more often. A likely cause is that every practice task asks for calls in every turn, so the training targets never show the
model declining; practice for tool use should include requests that no tool can serve. Function-calling work has met
this problem in offline training: Hammer adds training examples in which no offered function fits so that small on-device models stay
able to decline \citep{lin2025robust}, and our results show what on-the-job learning does without such data. Nor is this
the forgetting that continual fine-tuning is usually checked for \citep{kirkpatrick2017overcoming,luo2025empirical}.
LoRA with replay \citep{rolnick2019experience}, which forgets less than full fine-tuning \citep{biderman2024lora},
still changed the model's habits, and a check of retained skills alone would have missed it, since correct calls even rose for three models. Notes shifted the same balance in
either direction, and LoRA also erased Qwen3.5's memory score in every seed. An overall score blurs all of this: a model
that gains on the target category and loses its ability to decline may score the same overall as before. Evaluations of
learning on the job should therefore report each category, with the target named in advance.

\subsection{Fine-tuning reasoning models}\label{sec:reasoningft}
Plain teaching harmed the reasoning model, which led us to the follow-up arm, and the three arms together show that
what Qwen3-1.7B was trained on mattered more than whether its reasoning was kept. We expected the empty think
block in the expert targets to be the cause of the harm, by teaching the model to stop reasoning. Keeping the reasoning
steadied learning and cut the losses in live and non-live questions by more than half, but did not remove the harm
(correct abstention still fell by 20 points), and it was the only arm to lower the benchmark's target category
significantly. This suggests that the reasoning it learned to write fitted our
tasks rather than BFCL's. Only training on its own verified successes, in its own words, avoided harm everywhere; its benchmark gain over the
frozen score was not significant, but it gained 7.3 points more than plain teaching (significant).

A likely reason is distance from the model's own behaviour. Its passed attempts are text it already produces, so
training on them sharpens habits it has; expert calls, and reasoning written for them by a model that was given the
answer, pull it towards outputs it would not produce, and the pull spreads to other skills. This is the logic of
self-imitation and self-training \citep{oh2018self,zelikman2022star}, and our results suggest it matters more for
preserving a model's other skills than for raising its target score. Reasoning is now trained into models directly
\citep{guo2025deepseek,yang2025qwen3}; our results suggest that later fine-tuning on answers alone can undo part of that
training, and that rationalization \citep{zelikman2022star} protects it only in part. These results come from one
reasoning model, and teaching was also variable for Qwen3.5, so the instability is not unique to reasoning models.

\subsection{What one benchmark category can detect}\label{sec:transfer}
\begin{figure}[t]
\centering
\includegraphics[width=0.62\textwidth]{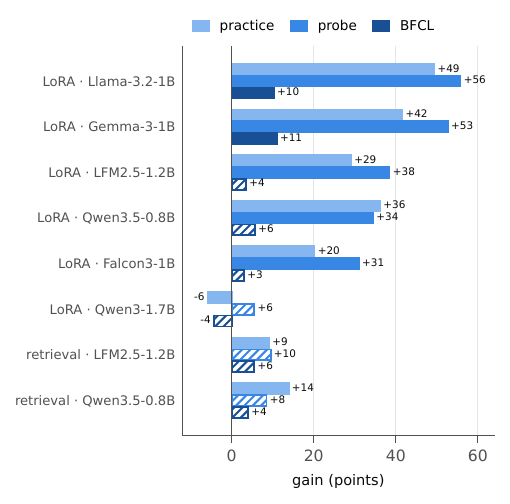}
\caption{Gain under oracle teaching at three distances from practice: on the practice tasks (against the frozen model),
on the unseen probe tasks (against the start) and on BFCL multi-turn base (against the frozen score). LoRA cells with three
seeds show the seed mean. Solid: significant after Holm correction; hatched: not significant. Not drawn: notes (no
gain at any stage), retrieval for the models below the floor (within two points of zero), and retrieval for Qwen3-1.7B (practice $-$6.0,
significant; no significant change on the probe or BFCL).}\label{fig:transfer}
\end{figure}
Why do gains shrink between practice and the benchmark? Fig.~\ref{fig:transfer} shows the gains at three distances
from practice. LoRA's large gains on our tasks reached unseen tasks of the same kind, often by more than on practice,
which averages over early tasks before anything was learned; but above the floor they arrived at the benchmark as a few
points.

The main reason is likely that our tasks are easier than BFCL's, and the frozen models show it: the three that solve any
multi-turn task each solved two and a half to three times as much of our probe as of BFCL multi-turn base (Qwen3-1.7B 51
against 20, LFM2.5 26 against 9, Qwen3.5 25.5 against 8.5). The first of our three generations spelled out every step,
which BFCL leaves to the model, and BFCL's tasks probably also demand longer plans and closer tracking of state. Our tasks
share one generator's style as well, so part of what was learned may be that style rather than the tools. This gap is
the price of never practising on BFCL's own questions, which we avoided because public benchmarks may leak into
training \citep{golchin2024time}. Learning on the
job, for these models, is real but local; practice tasks that are harder, more varied, or calibrated against the
benchmark's difficulty would test how far it can reach. The result is also a lesson about evaluation: for LFM2.5 and Qwen3.5, LoRA's probe
gains of 22 to 42.5 points arrived at the benchmark as a few points. On its 200-question target category none of these
survived correction for multiple comparisons; pooled over its 800 multi-turn questions, some did. A single benchmark
category is too blunt an instrument to judge learning on the job: a larger held-out test, or one pooled over categories
or seeds, is needed to tell a small gain from none. Benchmarks that score learning along the stream itself
\citep{wu2024streambench,wei2025evomemory} measure the first of our three distances; our results show how much the
other two can change the picture.

\subsection{Limitations and threats to validity}\label{sec:limits}
\emph{Scope.} The oracle makes these results a ceiling, not the behaviour of a deployable system that must judge
itself. The study covers one domain (BFCL's tools, multi-turn), practice tasks written by one LLM, six models of 0.8B to
1.7B nominal parameters, and one reasoning model.

\emph{Statistical power.} With 200 questions, the 95\% intervals on BFCL multi-turn base span about $\pm$5 points and
those on the probe about $\pm$7, and correcting for the 46 comparisons on multi-turn base raises the bar to about 9
points, so smaller gains cannot be told from zero: ``not significant'' means not shown, not
absent. Most cells have one seed, and the seeds we did run show that a single run can mislead (Qwen3-1.7B under
teaching ended the probe anywhere from $-$12 to +18).

\emph{Measurement noise.} BFCL's answers vary slightly between runs of the same model. Because retrieval adds nothing
to single-turn and memory questions, its exams repeat the frozen model there: a few per cent of answers changed in each
direction (up to 9\% in memory), and the net change stayed within 1.5 points, except in memory for Qwen3-1.7B (+2.6 to
+5.8 over three exams, one of them significant), whose frozen score comes from an earlier run. Changes of a few points in Qwen3-1.7B's memory score should therefore not be read as effects; for the other models
the noise stayed within 1.5 points, well below their memory losses (Section~\ref{sec:res-lora}) and the over-calling
effects of 30 to 75 points.

\emph{Implementation.} Settings were fixed before the runs and not tuned for any method, and another notes prompt or
retrieval budget might do better. Two of the six handlers are ours, and two models ran on a newer vLLM. LoRA adapts
fewer layers in LFM2.5 and Qwen3.5 than in the other models (Section~\ref{sec:methods}), it skipped hundreds of Falcon's and Gemma's training examples that were too long or did not fit in GPU memory (Section~\ref{sec:res-lora}), and retrieved examples use
BFCL's reference syntax rather than each model's own format. Costs were measured on server GPUs (L4 and A100), shared
in different ways, so they compare the methods but do not give on-device times. Adapters were hot-loaded during
practice and merged into the weights for the exam; the two are mathematically equivalent, but we did not check that they
give identical outputs.

\subsection{Implications for practice}\label{sec:guidance}
Given these limits, the results suggest four implications for systems that learn tool use on the job. They come from six models, one domain and oracle feedback, so we offer them as starting points to
test rather than as rules.
\begin{itemize}[leftmargin=1.5em,itemsep=1pt,topsep=3pt]
\item \emph{Let the route follow the model's starting point.} A frozen check on a few practice tasks may show whether
  context methods are open to a model at all; for the models below the floor, only fine-tuning on taught examples
  helped, and self-written notes helped no model (Sections~\ref{sec:res-notes} and~\ref{sec:floor}).
\item \emph{Consider teaching first and then learning from the model's own successes.} We did not test this schedule,
  but above the floor learning from the model's own successes gained no less than teaching on the benchmark's multi-turn questions, and it was
  the only LoRA arm that spared the reasoning model
  (Sections~\ref{sec:answers} and~\ref{sec:reasoningft}).
\item \emph{Include practice requests that no tool can serve.} This is the likely remedy for learning to call tools
  regardless (Section~\ref{sec:side}), although we did not test it.
\item \emph{Judge learning per category and outside the practice distribution,} on held-out tests large enough to
  resolve gains of a few points (Section~\ref{sec:transfer}).
\end{itemize}

\section{Conclusion}\label{sec:conclusion}
We built an evaluation protocol for learning on the job, practice on BFCL's tools with a held-out probe and the
official exam, and used it to ask which small models can learn tool use on the job, through which route and how far,
and how the feedback should match a model's starting point; the tasks, code and per-question results are released.

Which model to build on depends on a floor. Models that solve no multi-turn task learned little except through their
weights, and of these Llama-3.2-1B and Gemma-3-1B are the candidates, given taught examples; above the floor, LFM2.5
learned the most steadily and cheaply and Qwen3.5 the most. Of the three methods, only LoRA's gains held up clearly
beyond the practice tasks, and above the floor they arrived at the official benchmark as a few points, of which only
some reached significance when pooled over its multi-turn categories. Learning also changed more than the target skill:
after LoRA teaching every model called tools when none fits, and expert targets harmed the reasoning model's other
skills while its own successes did not. Teaching is needed below the floor; above it, learning from the model's own
successes gained no less on the benchmark's multi-turn questions, and it alone among the LoRA arms spared the reasoning model. Learning on the
job should therefore be judged per category and outside the practice distribution, on held-out tests larger than a
single benchmark category; Section~\ref{sec:guidance} draws out what this suggests for practice.

These results are a ceiling under perfect feedback, for six small models and one task domain, with costs measured on
server GPUs. Natural next steps are to test the floor directly, by checking whether a little fine-tuning first lets
context methods work for models below the floor; to combine the routes; and to replace the oracle with the model's own
judgement where the oracle shows learning.

\section*{Competing interests}
The author is affiliated with Decentralized Science, Inc., which funded this work and owns the intellectual property in
it and in the released code and data. The author declares no other known competing financial interests or personal
relationships that could have appeared to influence the work reported in this paper.

\section*{Funding}
This work was funded by Decentralized Science, Inc., which owns the intellectual property in the work and in the
released code and data. The code is released under the MIT licence and the data, notes and paper under CC BY 4.0, both
with copyright held by Decentralized Science, Inc. (files \texttt{LICENSE} and \texttt{LICENSE-DATA} in the repository
named under Data availability). Third-party benchmarks, models, data and libraries keep their own licences.

\section*{Data availability}
The code, the 2,400 practice tasks with their reference answers, the fixed split, the per-question results of every
run (practice, probe and BFCL), the statistical tests, the costs and the experiment notes are openly available at
\url{https://github.com/kratai-desci/research/tree/learning-potential} (code under the MIT licence; data under CC BY 4.0). The full step-by-step run logs, notes snapshots,
retrieval memories and LoRA adapters, too large for that repository, are available from the author on request.

\section*{Use of AI tools}
During the preparation of this work the author used Claude (Anthropic; Claude Opus 5.5, through Claude Code) to help
draft and edit the text of the manuscript and to write the code for the experiments, the statistical analysis and the
figures. After using this tool, the author reviewed and edited the content as
needed and takes full responsibility for the content of the published article.

\bibliography{refs}

@inproceedings{schick2023toolformer,
  title     = {Toolformer: Language Models Can Teach Themselves to Use Tools},
  author    = {Schick, Timo and Dwivedi-Yu, Jane and Dess{\`i}, Roberto and Raileanu, Roberta and Lomeli, Maria and Hambro, Eric and Zettlemoyer, Luke and Cancedda, Nicola and Scialom, Thomas},
  booktitle = {Advances in Neural Information Processing Systems 36 (NeurIPS 2023)},
  year      = {2023},
  pages     = {68539--68551},
  doi       = {10.52202/075280-2997},
  xeprint    = {2302.04761},
  archivePrefix = {arXiv},
  xurl       = {https://proceedings.neurips.cc/paper/2023/hash/d842425e4bf79ba039352da0f658a906-Abstract.html}
}

@inproceedings{patil2024gorilla,
  title     = {Gorilla: Large Language Model Connected with Massive {APIs}},
  author    = {Patil, Shishir G. and Zhang, Tianjun and Wang, Xin and Gonzalez, Joseph E.},
  booktitle = {Advances in Neural Information Processing Systems 37 (NeurIPS 2024)},
  year      = {2024},
  pages     = {126544--126565},
  doi       = {10.52202/079017-4020},
  xeprint    = {2305.15334},
  archivePrefix = {arXiv},
  xurl       = {https://proceedings.neurips.cc/paper_files/paper/2024/hash/e4c61f578ff07830f5c37378dd3ecb0d-Abstract-Conference.html}
}

@inproceedings{qin2024toolllm,
  title     = {{ToolLLM}: Facilitating Large Language Models to Master 16000+ Real-world {APIs}},
  author    = {Qin, Yujia and Liang, Shihao and Ye, Yining and Zhu, Kunlun and Yan, Lan and Lu, Yaxi and Lin, Yankai and Cong, Xin and Tang, Xiangru and Qian, Bill and others},
  booktitle = {The Twelfth International Conference on Learning Representations (ICLR 2024)},
  year      = {2024},
  eprint    = {2307.16789},
  archivePrefix = {arXiv},
  xurl       = {https://proceedings.iclr.cc/paper_files/paper/2024/hash/28e50ee5b72e90b50e7196fde8ea260e-Abstract-Conference.html}
}

@inproceedings{li2023apibank,
  title     = {{API-Bank}: A Comprehensive Benchmark for Tool-Augmented {LLMs}},
  author    = {Li, Minghao and Zhao, Yingxiu and Yu, Bowen and Song, Feifan and Li, Hangyu and Yu, Haiyang and Li, Zhoujun and Huang, Fei and Li, Yongbin},
  booktitle = {Proceedings of the 2023 Conference on Empirical Methods in Natural Language Processing},
  pages     = {3102--3116},
  address   = {Singapore},
  publisher = {Association for Computational Linguistics},
  year      = {2023},
  doi       = {10.18653/v1/2023.emnlp-main.187},
  xurl       = {https://aclanthology.org/2023.emnlp-main.187/}
}

@inproceedings{yao2025taubench,
  title     = {$\tau$-bench: A Benchmark for Tool-Agent-User Interaction in Real-World Domains},
  author    = {Yao, Shunyu and Shinn, Noah and Razavi, Pedram and Narasimhan, Karthik},
  booktitle = {The Thirteenth International Conference on Learning Representations (ICLR 2025)},
  pages     = {9965--10017},
  year      = {2025},
  eprint    = {2406.12045},
  archivePrefix = {arXiv},
  xurl       = {https://proceedings.iclr.cc/paper_files/paper/2025/hash/1b126cc38b8638e07bef37e7b2bb72bf-Abstract-Conference.html}
}

@inproceedings{patil2025berkeley,
  title     = {The {Berkeley Function Calling Leaderboard} ({BFCL}): From Tool Use to Agentic Evaluation of Large Language Models},
  author    = {Patil, Shishir G. and Mao, Huanzhi and Yan, Fanjia and Ji, Charlie Cheng-Jie and Suresh, Vishnu and Stoica, Ion and Gonzalez, Joseph E.},
  booktitle = {Proceedings of the 42nd International Conference on Machine Learning},
  series    = {Proceedings of Machine Learning Research},
  volume    = {267},
  pages     = {48371--48392},
  publisher = {PMLR},
  year      = {2025},
  url       = {https://proceedings.mlr.press/v267/patil25a.html}
}

@inproceedings{yao2023react,
  title     = {{ReAct}: Synergizing Reasoning and Acting in Language Models},
  author    = {Yao, Shunyu and Zhao, Jeffrey and Yu, Dian and Du, Nan and Shafran, Izhak and Narasimhan, Karthik and Cao, Yuan},
  booktitle = {The Eleventh International Conference on Learning Representations (ICLR 2023)},
  year      = {2023},
  eprint    = {2210.03629},
  archivePrefix = {arXiv},
  xurl       = {https://arxiv.org/abs/2210.03629}
}

@inproceedings{zhang2025xlam,
  title     = {{xLAM}: A Family of Large Action Models to Empower {AI} Agent Systems},
  author    = {Zhang, Jianguo and Lan, Tian and Zhu, Ming and Liu, Zuxin and Hoang, Thai and Kokane, Shirley and Yao, Weiran and Tan, Juntao and Liu, Zhiwei and Feng, Yihao and others},
  booktitle = {Proceedings of the 2025 Conference of the Nations of the Americas Chapter of the Association for Computational Linguistics: Human Language Technologies (Volume 1: Long Papers)},
  pages     = {11583--11597},
  address   = {Albuquerque, New Mexico},
  publisher = {Association for Computational Linguistics},
  year      = {2025},
  doi       = {10.18653/v1/2025.naacl-long.578},
  xurl       = {https://aclanthology.org/2025.naacl-long.578/}
}

@inproceedings{liu2025toolace,
  title     = {{ToolACE}: Winning the Points of {LLM} Function Calling},
  author    = {Liu, Weiwen and Huang, Xu and Zeng, Xingshan and Hao, Xinlong and Yu, Shuai and Li, Dexun and Wang, Shuai and Gan, Weinan and Liu, Zhengying and Yu, Yuanqing and others},
  booktitle = {The Thirteenth International Conference on Learning Representations (ICLR 2025)},
  year      = {2025},
  eprint    = {2409.00920},
  archivePrefix = {arXiv},
  xurl       = {https://proceedings.iclr.cc/paper_files/paper/2025/hash/663865ea167425c6c562cb0b6bcf76c7-Abstract-Conference.html}
}

@inproceedings{lin2025robust,
  title     = {Robust Function-Calling for On-Device Language Model via Function Masking},
  author    = {Lin, Qiqiang and Wen, Muning and Peng, Qiuying and Nie, Guanyu and Liao, Junwei and Wang, Jun and Mo, Xiaoyun and Zhou, Jiamu and Cheng, Cheng and Zhao, Yin and others},
  booktitle = {The Thirteenth International Conference on Learning Representations (ICLR 2025)},
  year      = {2025},
  eprint    = {2410.04587},
  archivePrefix = {arXiv},
  xurl       = {https://proceedings.iclr.cc/paper_files/paper/2025/hash/d45e0bfb5a39477d56b55c0824200008-Abstract-Conference.html}
}

@inproceedings{qian2025toolrl,
  title     = {{ToolRL}: Reward is All Tool Learning Needs},
  author    = {Qian, Cheng and Acikgoz, Emre Can and He, Qi and Wang, Hongru and Chen, Xiusi and Hakkani-T{\"u}r, Dilek and Tur, Gokhan and Ji, Heng},
  booktitle = {Advances in Neural Information Processing Systems 38 (NeurIPS 2025)},
  year      = {2025},
  doi       = {10.52202/085713-3524},
  xeprint   = {2504.13958},
  archivePrefix = {arXiv},
  xurl       = {https://papers.neurips.cc/paper_files/paper/2025/hash/97c5b2707228e7e3fb67e4ecc2e0e607-Abstract-Conference.html}
}

@article{qu2025tool,
  title     = {Tool Learning with Large Language Models: A Survey},
  author    = {Qu, Changle and Dai, Sunhao and Wei, Xiaochi and Cai, Hengyi and Wang, Shuaiqiang and Yin, Dawei and Xu, Jun and Wen, Ji-Rong},
  journal   = {Frontiers of Computer Science},
  volume    = {19},
  number    = {8},
  pages     = {198343},
  year      = {2025},
  doi       = {10.1007/s11704-024-40678-2},
  xeprint    = {2405.17935},
  archivePrefix = {arXiv},
  xurl       = {https://doi.org/10.1007/s11704-024-40678-2}
}

@article{yang2025qwen3,
  title     = {Qwen3 Technical Report},
  author    = {Yang, An and Li, Anfeng and Yang, Baosong and Zhang, Beichen and Hui, Binyuan and Zheng, Bo and Yu, Bowen and Gao, Chang and Huang, Chengen and Lv, Chenxu and others},
  journal   = {arXiv preprint arXiv:2505.09388},
  year      = {2025},
  xeprint   = {2505.09388},
  archivePrefix = {arXiv},
  xurl       = {https://arxiv.org/abs/2505.09388}
}

@misc{meta2024llama32,
  title        = {Llama 3.2: Revolutionizing Edge {AI} and Vision with Open, Customizable Models},
  author       = {{Meta}},
  year         = {2024},
  url          = {https://ai.meta.com/blog/llama-3-2-connect-2024-vision-edge-mobile-devices/},
  note         = {Blog post. Accessed 23 November 2026}
}

@article{aamodt1994case,
  title     = {Case-Based Reasoning: Foundational Issues, Methodological Variations, and System Approaches},
  author    = {Aamodt, Agnar and Plaza, Enric},
  journal   = {AI Communications},
  volume    = {7},
  number    = {1},
  pages     = {39--59},
  year      = {1994},
  doi       = {10.3233/AIC-1994-7104}
}

@article{grattafiori2024llama,
  title     = {The {Llama} 3 Herd of Models},
  author    = {Grattafiori, Aaron and Dubey, Abhimanyu and Jauhri, Abhinav and Pandey, Abhinav and Kadian, Abhishek and Al-Dahle, Ahmad and Letman, Aiesha and Mathur, Akhil and Schelten, Alan and Vaughan, Alex and others},
  journal   = {arXiv preprint arXiv:2407.21783},
  year      = {2024},
  xeprint   = {2407.21783},
  archivePrefix = {arXiv},
  xurl       = {https://arxiv.org/abs/2407.21783}
}

@article{gemmateam2025gemma,
  title     = {Gemma 3 Technical Report},
  author    = {{Gemma Team} and Kamath, Aishwarya and Ferret, Johan and Pathak, Shreya and Vieillard, Nino and Merhej, Ramona and Perrin, Sarah and Matejovicova, Tatiana and Ram{\'e}, Alexandre and Rivi{\`e}re, Morgane and others},
  journal   = {arXiv preprint arXiv:2503.19786},
  year      = {2025},
  xeprint   = {2503.19786},
  archivePrefix = {arXiv},
  xurl       = {https://arxiv.org/abs/2503.19786}
}

@misc{falconllmteam2024falcon,
  title        = {The {Falcon} 3 Family of Open Models},
  author       = {{Falcon-LLM Team}},
  year         = {2024},
  url          = {https://huggingface.co/blog/falcon3},
  note         = {Blog post. Accessed 22 November 2026}
}

@article{amini2025lfm2,
  title     = {{LFM2} Technical Report},
  author    = {Amini, Alexander and Banaszak, Anna and Benoit, Harold and B{\"o}{\"o}k, Arthur and Dakhran, Tarek and Duong, Song and Eng, Alfred and Fernandes, Fernando and H{\"a}rk{\"o}nen, Marc and Harrington, Anne and others},
  journal   = {arXiv preprint arXiv:2511.23404},
  year      = {2025},
  xeprint   = {2511.23404},
  archivePrefix = {arXiv},
  xurl       = {https://arxiv.org/abs/2511.23404}
}

@misc{liquidai2026introducing,
  title        = {Introducing {LFM2.5}: The Next Generation of On-Device {AI}},
  author       = {{Liquid AI}},
  year         = {2026},
  url          = {https://www.liquid.ai/blog/introducing-lfm2-5-the-next-generation-of-on-device-ai},
  note         = {Blog post. Accessed 22 November 2026}
}

@misc{qwenteam2026qwen35,
  title        = {{Qwen3.5}: Towards Native Multimodal Agents},
  author       = {{Qwen Team}},
  year         = {2026},
  url          = {https://qwen.ai/blog?id=qwen3.5},
  note         = {Model card: \url{https://huggingface.co/Qwen/Qwen3.5-0.8B}. Accessed 22 November 2026}
}

@article{wang2025comprehensive,
  title     = {A Comprehensive Survey of Small Language Models in the Era of Large Language Models: Techniques, Enhancements, Applications, Collaboration with {LLMs}, and Trustworthiness},
  author    = {Wang, Fali and Zhang, Zhiwei and Zhang, Xianren and Wu, Zongyu and Mo, Tzuhao and Lu, Qiuhao and Wang, Wanjing and Li, Rui and Xu, Junjie and Tang, Xianfeng and others},
  journal   = {ACM Transactions on Intelligent Systems and Technology},
  volume    = {16},
  number    = {6},
  pages     = {1--87},
  note      = {Article 145},
  year      = {2025},
  doi       = {10.1145/3768165},
  xeprint    = {2411.03350},
  archivePrefix = {arXiv},
  xurl       = {https://doi.org/10.1145/3768165}
}

@inproceedings{shinn2023reflexion,
  title     = {Reflexion: Language Agents with Verbal Reinforcement Learning},
  author    = {Shinn, Noah and Cassano, Federico and Gopinath, Ashwin and Narasimhan, Karthik and Yao, Shunyu},
  booktitle = {Advances in Neural Information Processing Systems},
  volume    = {36},
  year      = {2023},
  pages     = {8634--8652},
  doi       = {10.52202/075280-0377},
  xeprint   = {2303.11366},
  archivePrefix = {arXiv},
  xurl       = {https://arxiv.org/abs/2303.11366}
}

@inproceedings{suzgun2026dynamic,
  title     = {Dynamic Cheatsheet: Test-Time Learning with Adaptive Memory},
  author    = {Suzgun, Mirac and Yuksekgonul, Mert and Bianchi, Federico and Jurafsky, Dan and Zou, James},
  booktitle = {Proceedings of the 19th Conference of the European Chapter of the Association for Computational Linguistics (Volume 1: Long Papers)},
  pages     = {7080--7106},
  year      = {2026},
  doi       = {10.18653/v1/2026.eacl-long.333},
  xeprint    = {2504.07952},
  archivePrefix = {arXiv},
  xurl       = {https://doi.org/10.18653/v1/2026.eacl-long.333}
}

@inproceedings{zhang2026agentic,
  title     = {Agentic Context Engineering: Evolving Contexts for Self-Improving Language Models},
  author    = {Zhang, Qizheng and Hu, Changran and Upasani, Shubhangi and Ma, Boyuan and Hong, Fenglu and Kamanuru, Vamsidhar and Rainton, Jay and Wu, Chen and Ji, Mengmeng and Li, Hanchen and Thakker, Urmish and Zou, James and Olukotun, Kunle},
  booktitle = {International Conference on Learning Representations},
  year      = {2026},
  eprint    = {2510.04618},
  archivePrefix = {arXiv},
  xurl       = {https://arxiv.org/abs/2510.04618}
}

@inproceedings{zhao2024expel,
  title     = {{ExpeL}: {LLM} Agents Are Experiential Learners},
  author    = {Zhao, Andrew and Huang, Daniel and Xu, Quentin and Lin, Matthieu and Liu, Yong-Jin and Huang, Gao},
  booktitle = {Proceedings of the AAAI Conference on Artificial Intelligence},
  volume    = {38},
  number    = {17},
  pages     = {19632--19642},
  year      = {2024},
  doi       = {10.1609/aaai.v38i17.29936},
  xurl       = {https://doi.org/10.1609/aaai.v38i17.29936}
}

@inproceedings{wang2025agent,
  title     = {Agent Workflow Memory},
  author    = {Wang, Zora Zhiruo and Mao, Jiayuan and Fried, Daniel and Neubig, Graham},
  booktitle = {Proceedings of the 42nd International Conference on Machine Learning},
  series    = {Proceedings of Machine Learning Research},
  volume    = {267},
  pages     = {63897--63911},
  year      = {2025},
  eprint    = {2409.07429},
  archivePrefix = {arXiv},
  xurl       = {https://proceedings.mlr.press/v267/wang25bx.html}
}

@inproceedings{brown2020language,
  title     = {Language Models are Few-Shot Learners},
  author    = {Brown, Tom B. and Mann, Benjamin and Ryder, Nick and Subbiah, Melanie and Kaplan, Jared and Dhariwal, Prafulla and Neelakantan, Arvind and Shyam, Pranav and Sastry, Girish and Askell, Amanda and others},
  booktitle = {Advances in Neural Information Processing Systems},
  volume    = {33},
  pages     = {1877--1901},
  year      = {2020},
  eprint    = {2005.14165},
  archivePrefix = {arXiv},
  xurl       = {https://arxiv.org/abs/2005.14165}
}

@inproceedings{lewis2020retrieval,
  title     = {Retrieval-Augmented Generation for Knowledge-Intensive {NLP} Tasks},
  author    = {Lewis, Patrick and Perez, Ethan and Piktus, Aleksandra and Petroni, Fabio and Karpukhin, Vladimir and Goyal, Naman and K{\"u}ttler, Heinrich and Lewis, Mike and Yih, Wen-tau and Rockt{\"a}schel, Tim and others},
  booktitle = {Advances in Neural Information Processing Systems},
  volume    = {33},
  pages     = {9459--9474},
  year      = {2020},
  eprint    = {2005.11401},
  archivePrefix = {arXiv},
  xurl       = {https://arxiv.org/abs/2005.11401}
}

@inproceedings{zheng2024synapse,
  title     = {Synapse: Trajectory-as-Exemplar Prompting with Memory for Computer Control},
  author    = {Zheng, Longtao and Wang, Rundong and Wang, Xinrun and An, Bo},
  booktitle = {International Conference on Learning Representations},
  year      = {2024},
  eprint    = {2306.07863},
  archivePrefix = {arXiv},
  xurl       = {https://arxiv.org/abs/2306.07863}
}

@inproceedings{liu2022what,
  title     = {What Makes Good In-Context Examples for {GPT}-3?},
  author    = {Liu, Jiachang and Shen, Dinghan and Zhang, Yizhe and Dolan, Bill and Carin, Lawrence and Chen, Weizhu},
  booktitle = {Proceedings of Deep Learning Inside Out (DeeLIO 2022): The 3rd Workshop on Knowledge Extraction and Integration for Deep Learning Architectures},
  pages     = {100--114},
  year      = {2022},
  doi       = {10.18653/v1/2022.deelio-1.10},
  xurl       = {https://doi.org/10.18653/v1/2022.deelio-1.10}
}

@inproceedings{reimers2019sentence,
  title     = {Sentence-{BERT}: Sentence Embeddings using {S}iamese {BERT}-Networks},
  author    = {Reimers, Nils and Gurevych, Iryna},
  booktitle = {Proceedings of the 2019 Conference on Empirical Methods in Natural Language Processing and the 9th International Joint Conference on Natural Language Processing (EMNLP-IJCNLP)},
  pages     = {3980--3990},
  year      = {2019},
  doi       = {10.18653/v1/D19-1410},
  xurl       = {https://doi.org/10.18653/v1/D19-1410}
}

@inproceedings{wang2020minilm,
  title     = {{MiniLM}: Deep Self-Attention Distillation for Task-Agnostic Compression of Pre-Trained Transformers},
  author    = {Wang, Wenhui and Wei, Furu and Dong, Li and Bao, Hangbo and Yang, Nan and Zhou, Ming},
  booktitle = {Advances in Neural Information Processing Systems},
  volume    = {33},
  year      = {2020},
  eprint    = {2002.10957},
  archivePrefix = {arXiv},
  xurl       = {https://arxiv.org/abs/2002.10957}
}

@inproceedings{hu2022lora,
  title     = {{LoRA}: Low-Rank Adaptation of Large Language Models},
  author    = {Hu, Edward J. and Shen, Yelong and Wallis, Phillip and Allen-Zhu, Zeyuan and Li, Yuanzhi and Wang, Shean and Wang, Lu and Chen, Weizhu},
  booktitle = {International Conference on Learning Representations},
  year      = {2022},
  eprint    = {2106.09685},
  archivePrefix = {arXiv},
  xurl       = {https://arxiv.org/abs/2106.09685}
}

@article{kirkpatrick2017overcoming,
  title     = {Overcoming catastrophic forgetting in neural networks},
  author    = {Kirkpatrick, James and Pascanu, Razvan and Rabinowitz, Neil and Veness, Joel and Desjardins, Guillaume and Rusu, Andrei A. and Milan, Kieran and Quan, John and Ramalho, Tiago and Grabska-Barwinska, Agnieszka and others},
  journal   = {Proceedings of the National Academy of Sciences},
  volume    = {114},
  number    = {13},
  pages     = {3521--3526},
  year      = {2017},
  doi       = {10.1073/pnas.1611835114},
  xurl       = {https://doi.org/10.1073/pnas.1611835114}
}

@inproceedings{rolnick2019experience,
  title     = {Experience Replay for Continual Learning},
  author    = {Rolnick, David and Ahuja, Arun and Schwarz, Jonathan and Lillicrap, Timothy P. and Wayne, Greg},
  booktitle = {Advances in Neural Information Processing Systems},
  volume    = {32},
  year      = {2019},
  eprint    = {1811.11682},
  archivePrefix = {arXiv},
  xurl       = {https://arxiv.org/abs/1811.11682}
}

@article{biderman2024lora,
  title     = {{LoRA} Learns Less and Forgets Less},
  author    = {Biderman, Dan and Portes, Jacob and Gonzalez Ortiz, Jose Javier and Paul, Mansheej and Greengard, Philip and Jennings, Connor and King, Daniel and Havens, Sam and Chiley, Vitaliy and Frankle, Jonathan and others},
  journal   = {Transactions on Machine Learning Research},
  year      = {2024},
  eprint    = {2405.09673},
  archivePrefix = {arXiv},
  xurl       = {https://arxiv.org/abs/2405.09673}
}

@article{luo2025empirical,
  title     = {An Empirical Study of Catastrophic Forgetting in Large Language Models During Continual Fine-Tuning},
  author    = {Luo, Yun and Yang, Zhen and Meng, Fandong and Li, Yafu and Zhou, Jie and Zhang, Yue},
  journal   = {IEEE Transactions on Audio, Speech and Language Processing},
  volume    = {33},
  pages     = {3776--3786},
  year      = {2025},
  doi       = {10.1109/TASLPRO.2025.3606231},
  xeprint    = {2308.08747},
  archivePrefix = {arXiv},
  xurl       = {https://doi.org/10.1109/TASLPRO.2025.3606231}
}

@article{shi2025continual,
  title     = {Continual Learning of Large Language Models: A Comprehensive Survey},
  author    = {Shi, Haizhou and Xu, Zihao and Wang, Hengyi and Qin, Weiyi and Wang, Wenyuan and Wang, Yibin and Wang, Zifeng and Ebrahimi, Sayna and Wang, Hao},
  journal   = {ACM Computing Surveys},
  volume    = {58},
  number    = {5},
  pages     = {1--42},
  year      = {2025},
  doi       = {10.1145/3735633},
  xeprint    = {2404.16789},
  archivePrefix = {arXiv},
  xurl       = {https://doi.org/10.1145/3735633}
}

@inproceedings{zelikman2022star,
  title     = {{STaR}: Bootstrapping Reasoning With Reasoning},
  author    = {Zelikman, Eric and Wu, Yuhuai and Mu, Jesse and Goodman, Noah D.},
  booktitle = {Advances in Neural Information Processing Systems},
  volume    = {35},
  year      = {2022},
  eprint    = {2203.14465},
  archivePrefix = {arXiv},
  xurl       = {https://arxiv.org/abs/2203.14465}
}

@article{singh2024beyond,
  title     = {Beyond Human Data: Scaling Self-Training for Problem-Solving with Language Models},
  author    = {Singh, Avi and Co-Reyes, John D. and Agarwal, Rishabh and Anand, Ankesh and Patil, Piyush and Garcia, Xavier and Liu, Peter J. and Harrison, James and Lee, Jaehoon and Xu, Kelvin and others},
  journal   = {Transactions on Machine Learning Research},
  year      = {2024},
  eprint    = {2312.06585},
  archivePrefix = {arXiv},
  xurl       = {https://arxiv.org/abs/2312.06585}
}

@inproceedings{oh2018self,
  title     = {Self-Imitation Learning},
  author    = {Oh, Junhyuk and Guo, Yijie and Singh, Satinder and Lee, Honglak},
  booktitle = {Proceedings of the 35th International Conference on Machine Learning},
  series    = {Proceedings of Machine Learning Research},
  volume    = {80},
  year      = {2018},
  eprint    = {1806.05635},
  archivePrefix = {arXiv},
  xurl       = {https://arxiv.org/abs/1806.05635}
}

@inproceedings{wei2022chain,
  title     = {Chain-of-Thought Prompting Elicits Reasoning in Large Language Models},
  author    = {Wei, Jason and Wang, Xuezhi and Schuurmans, Dale and Bosma, Maarten and Ichter, Brian and Xia, Fei and Chi, Ed and Le, Quoc and Zhou, Denny},
  booktitle = {Advances in Neural Information Processing Systems},
  volume    = {35},
  year      = {2022},
  eprint    = {2201.11903},
  archivePrefix = {arXiv},
  xurl       = {https://arxiv.org/abs/2201.11903}
}

@article{guo2025deepseek,
  title     = {{DeepSeek-R1} incentivizes reasoning in {LLMs} through reinforcement learning},
  author    = {Guo, Daya and Yang, Dejian and Zhang, Haowei and Song, Junxiao and Wang, Peiyi and Zhu, Qihao and Xu, Runxin and Zhang, Ruoyu and Ma, Shirong and Bi, Xiao and others},
  journal   = {Nature},
  volume    = {645},
  number    = {8081},
  pages     = {633--638},
  year      = {2025},
  doi       = {10.1038/s41586-025-09422-z},
  xeprint    = {2501.12948},
  archivePrefix = {arXiv},
  xurl       = {https://doi.org/10.1038/s41586-025-09422-z}
}

@article{mcnemar1947note,
  author  = {McNemar, Quinn},
  title   = {Note on the sampling error of the difference between correlated proportions or percentages},
  journal = {Psychometrika},
  volume  = {12},
  number  = {2},
  pages   = {153--157},
  year    = {1947},
  doi     = {10.1007/BF02295996}
}

@article{dietterich1998approximate,
  author  = {Dietterich, Thomas G.},
  title   = {Approximate statistical tests for comparing supervised classification learning algorithms},
  journal = {Neural Computation},
  volume  = {10},
  number  = {7},
  pages   = {1895--1923},
  year    = {1998},
  doi     = {10.1162/089976698300017197}
}

@book{efron1993introduction,
  author    = {Efron, Bradley and Tibshirani, Robert J.},
  title     = {An Introduction to the Bootstrap},
  publisher = {Chapman \& Hall},
  address   = {New York},
  year      = {1993},
  isbn      = {9780412042317},
  doi       = {10.1007/978-1-4899-4541-9}
}

@article{holm1979simple,
  author  = {Holm, Sture},
  title   = {A simple sequentially rejective multiple test procedure},
  journal = {Scandinavian Journal of Statistics},
  volume  = {6},
  number  = {2},
  pages   = {65--70},
  year    = {1979},
  url     = {https://www.jstor.org/stable/4615733}
}

@inproceedings{golchin2024time,
  author    = {Golchin, Shahriar and Surdeanu, Mihai},
  title     = {Time Travel in {LLMs}: Tracing Data Contamination in Large Language Models},
  booktitle = {The Twelfth International Conference on Learning Representations (ICLR)},
  year      = {2024},
  eprint    = {2308.08493},
  archivePrefix = {arXiv},
  xurl       = {https://arxiv.org/abs/2308.08493}
}

@inproceedings{kwon2023efficient,
  author    = {Kwon, Woosuk and Li, Zhuohan and Zhuang, Siyuan and Sheng, Ying and Zheng, Lianmin and Yu, Cody Hao and Gonzalez, Joseph and Zhang, Hao and Stoica, Ion},
  title     = {Efficient Memory Management for Large Language Model Serving with {PagedAttention}},
  booktitle = {Proceedings of the 29th Symposium on Operating Systems Principles (SOSP '23)},
  pages     = {611--626},
  year      = {2023},
  publisher = {ACM},
  doi       = {10.1145/3600006.3613165}
}

@misc{mangrulkar2022peft,
  author       = {Mangrulkar, Sourab and Gugger, Sylvain and Debut, Lysandre and Belkada, Younes and Paul, Sayak and Bossan, Benjamin and Tietz, Marian},
  title        = {{PEFT}: State-of-the-art Parameter-Efficient Fine-Tuning methods},
  year         = {2022},
  url          = {https://github.com/huggingface/peft}
}

@inproceedings{wu2024streambench,
  title     = {{StreamBench}: Towards Benchmarking Continuous Improvement of Language Agents},
  author    = {Wu, Cheng-Kuang and Tam, Zhi Rui and Lin, Chieh-Yen and Chen, Yun-Nung and Lee, Hung-yi},
  booktitle = {Advances in Neural Information Processing Systems 37 (NeurIPS 2024), Datasets and Benchmarks Track},
  year      = {2024},
  eprint    = {2406.08747},
  archivePrefix = {arXiv}
}

@article{zheng2025lifelongagentbench,
  title     = {{LifelongAgentBench}: Evaluating {LLM} Agents as Lifelong Learners},
  author    = {Zheng, Junhao and Cai, Xidi and Li, Qiuke and Zhang, Duzhen and Li, ZhongZhi and Zhang, Yingying and Song, Le and Ma, Qianli},
  journal   = {arXiv preprint arXiv:2505.11942},
  year      = {2025}
}

@article{wei2025evomemory,
  title     = {{Evo-Memory}: Benchmarking {LLM} Agent Test-time Learning with Self-Evolving Memory},
  author    = {Wei, Tianxin and Sachdeva, Noveen and Coleman, Benjamin and He, Zhankui and Bei, Yuanchen and Ning, Xuying and Ai, Mengting and Li, Yunzhe and He, Jingrui and Chi, Ed H. and others},
  journal   = {arXiv preprint arXiv:2511.20857},
  year      = {2025}
}

@article{jin2025multi,
  author  = {Jin, Yu and Liu, Jie and Chen, Shaowei},
  title   = {Multi-{LoRA} continual learning based instruction tuning framework for universal information extraction},
  journal = {Knowledge-Based Systems},
  volume  = {308},
  pages   = {112750},
  year    = {2025},
  doi     = {10.1016/j.knosys.2024.112750}
}

@article{liu2026automating,
  author  = {Liu, Yang and Abulawi, Zaid and Garimidi, Abhiram and Lim, Doyeong},
  title   = {Automating data-driven modeling and analysis for engineering applications using large language model agents},
  journal = {Knowledge-Based Systems},
  volume  = {343},
  pages   = {115989},
  year    = {2026},
  doi     = {10.1016/j.knosys.2026.115989}
}

@inproceedings{mosbach2023few,
  title     = {Few-shot Fine-tuning vs. In-context Learning: A Fair Comparison and Evaluation},
  author    = {Mosbach, Marius and Pimentel, Tiago and Ravfogel, Shauli and Klakow, Dietrich and Elazar, Yanai},
  booktitle = {Findings of the Association for Computational Linguistics: ACL 2023},
  pages     = {12284--12314},
  publisher = {Association for Computational Linguistics},
  year      = {2023},
  doi       = {10.18653/v1/2023.findings-acl.779}
}

@inproceedings{ovadia2024fine,
  title     = {Fine-Tuning or Retrieval? Comparing Knowledge Injection in {LLMs}},
  author    = {Ovadia, Oded and Brief, Menachem and Mishaeli, Moshik and Elisha, Oren},
  booktitle = {Proceedings of the 2024 Conference on Empirical Methods in Natural Language Processing},
  pages     = {237--250},
  publisher = {Association for Computational Linguistics},
  year      = {2024},
  doi       = {10.18653/v1/2024.emnlp-main.15}
}

@inproceedings{erdogan2024tinyagent,
  title     = {{TinyAgent}: Function Calling at the Edge},
  author    = {Erdogan, Lutfi Eren and Lee, Nicholas and Jha, Siddharth and Kim, Sehoon and Tabrizi, Ryan and Moon, Suhong and Hooper, Coleman Richard Charles and Anumanchipalli, Gopala and Keutzer, Kurt and Gholami, Amir},
  booktitle = {Proceedings of the 2024 Conference on Empirical Methods in Natural Language Processing: System Demonstrations},
  pages     = {80--88},
  publisher = {Association for Computational Linguistics},
  year      = {2024},
  doi       = {10.18653/v1/2024.emnlp-demo.9}
}

@inproceedings{soudani2024fine,
  title     = {Fine Tuning vs. Retrieval Augmented Generation for Less Popular Knowledge},
  author    = {Soudani, Heydar and Kanoulas, Evangelos and Hasibi, Faegheh},
  booktitle = {Proceedings of the 2024 Annual International ACM SIGIR Conference on Research and Development in Information Retrieval in the Asia Pacific Region (SIGIR-AP 2024)},
  pages     = {12--22},
  publisher = {Association for Computing Machinery},
  year      = {2024},
  doi       = {10.1145/3673791.3698415}
}
\bibliographystyle{tmlr}

\end{document}